%% file: main.tex
\documentclass[10pt]{article}
\usepackage[preprint]{tmlr}
\usepackage[utf8]{inputenc}
\usepackage[T1]{fontenc}
\usepackage{microtype,graphicx,booktabs,amsmath,amssymb,array}
\usepackage{subcaption,enumitem}
\usepackage{hyperref}
\usepackage[capitalize,noabbrev]{cleveref}
\usepackage{float}
\title{Encoder-Heavy and Sparse: Allocating Capacity in Encoder-Decoder Protein Language Models}
\author{%
\raggedright\name
\mbox{Mufan~Qiu$^{1}$\thanks{Work done during an internship at Amazon. Correspondence to \texttt{mufan@cs.unc.edu} and \texttt{mkarimii@amazon.com}.}\hspace{0.32em},}
\mbox{Sharmi~Banerjee$^{2}$,}
\mbox{Athanasios~Nikolakopoulos$^{2}$,}
\mbox{Gherman~Uritskiy$^{2}$,}
\mbox{Hamid~Mohamadi$^{2}$,}
\mbox{Huda~Khayrallah$^{2}$,}
\mbox{Jonah~Noh$^{2}$,}
\mbox{Jiachen~Li$^{2}$,}
\mbox{Mostafa~Karimi$^{2}$,}
\mbox{Tianlong~Chen$^{1}$,}
\mbox{Bella~Dubrov$^{2}$,}
\mbox{Shang~Shang$^{2}$} \\[0.45em]
\addr $^{1}$University of North Carolina at Chapel Hill \qquad $^{2}$Amazon%
}

\begin{document}
\maketitle

\begin{abstract}
Protein language models (PLMs) support structure prediction, function annotation and protein engineering. Most widely used PLMs are encoder-only; encoder-decoder PLMs such as ProtT5, Ankh and ProstT5 pair bidirectional sequence representations with conditional sequence prediction. How such a model should divide its capacity, between the encoder and the decoder and between dense and sparse Mixture-of-Experts (MoE) feed-forward layers, has not been measured across model scale and training data. We train 120 encoder-decoder PLMs spanning four scales from 40M to 1B active parameters, three encoder/decoder allocations of a fixed layer budget, dense and MoE feed-forward layers, and 8B to 128B training tokens, and we evaluate them by pre-training loss, zero-shot fitness prediction on 217 ProteinGym deep mutational scanning assays, and 21 supervised tasks. Two allocation rules follow. First, giving five-sixths of the layers to the encoder improves zero-shot fitness prediction in every matched comparison from 8B to 64B tokens, raising mean Spearman correlation by 0.068 for dense and 0.090 for MoE models while using 7--10\% fewer active parameters; at the measured 8B-versus-64B endpoints for 100M--500M MoE models, a 5-of-6 model trained on 8B tokens scores at least as high as a symmetric model trained on 64B tokens. Second, MoE lowers the pre-training loss frontier and improves fitness prediction in all five ProteinGym function categories, and encoder-heavy allocation strengthens its advantage on most supervised tasks. Used together, the two rules raise mean ProteinGym Spearman correlation by 0.125 on average over the symmetric dense design, improving every matched comparison. Because protein sequence databases are small relative to current compute budgets, placing capacity in the encoder and in sparse experts gives a data-efficient way to scale encoder-decoder PLMs.
\end{abstract}

\section{Introduction}

Protein language models (PLMs) learn from large sequence databases and support structure prediction, function annotation and protein engineering. Most widely used PLMs, such as ESM-2~\citep{lin2023esm2}, are encoder-only. Encoder-decoder PLMs, including ProtT5~\citep{elnaggar2020prottrans}, Ankh~\citep{elnaggar2023ankh} and ProstT5~\citep{heinzinger2024bilingual}, add a decoder that predicts sequence conditioned on a bidirectional encoding of the input. One model then provides representations through its encoder and conditional sequence scores through its decoder, which supports tasks such as translating between amino-acid sequence and structure tokens~\citep{heinzinger2024bilingual}. The family also learns strong representations: in our frozen-probing evaluation, ProstT5 exceeds ESM-2-15B on 9 of 18 BioMAP tasks (10 of 21 including PPI; Appendix~\ref{app:baselines}).

An encoder-decoder model has to decide where its capacity goes while retaining its decoder for conditional prediction and sequence-to-structure translation. When a PLM is used for embeddings, the decoder does not contribute to the representation, which raises the question of whether the decoder can be made smaller without losing what conditional prediction offers. Ankh~\citep{elnaggar2023ankh} chose a 2:1 encoder-heavy layer split from a single-scale ablation on supervised tasks. Sparse Mixture-of-Experts (MoE) layers are a second lever: they add parameters without adding per-token computation~\citep{lepikhin2020gshard,fedus2022switch}, and they now appear in encoder-only and decoder-only PLMs~\citep{sun2024aido,bhatnagar2025progen3}. How the encoder/decoder split and sparsity behave as model size and training data grow has not been measured; PLM scaling studies have focused on masked and causal language models~\citep{cheng2024training}. The question matters because protein sequence data are limited relative to available compute: repeating the commonly used UniRef database gives diminishing returns for causal PLMs and overfitting for masked PLMs~\citep{cheng2024training}. Allocation choices that make better use of each training token are therefore especially valuable.

\begin{figure}[t]
\centering
\includegraphics[width=\textwidth]{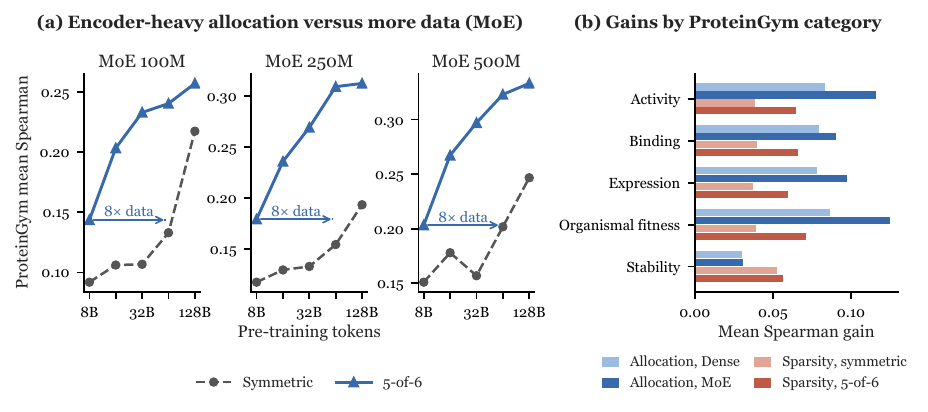}
\caption{Main results. \textbf{(a)} ProteinGym mean Spearman correlation of MoE models against pre-training tokens (8B--128B) for the symmetric (dashed) and 5-of-6 encoder-heavy (solid) allocations. At 100M, 250M and 500M, the 5-of-6 model trained on 8B tokens scores at least as high as the symmetric model trained on 64B tokens (arrows). \textbf{(b)} Mean ProteinGym gain by function category over matched 8B--64B pairs of the same scale and training budget: allocation bars compare 5-of-6 with symmetric within a family, and sparsity bars compare MoE with Dense within an allocation.}
\label{fig:overview}
\end{figure}

We study both levers in a controlled grid of 120 encoder-decoder PLMs: four nominal scales spanning 40M to 1B active parameters, three allocations of a fixed layer budget between encoder and decoder (symmetric, 4-of-6 and 5-of-6), dense and MoE feed-forward layers, and training budgets from 8B to 128B tokens. A training-recipe study fixes the normalization, expert-sharing and routing choices used throughout. We evaluate the grid by pre-training loss, by zero-shot fitness prediction on 217 ProteinGym deep mutational scanning assays~\citep{notin2023proteingym}, which scores variants with the decoder, and by 21 supervised tasks read out from the encoder with frozen probes and targeted low-rank adaptation (LoRA)~\citep{hu2022lora}.

The results give two allocation rules (Figure~\ref{fig:overview}). First, encoder-heavy allocation acts as a substitute for training data in decoder-based fitness prediction. Giving five-sixths of the layers to the encoder improves ProteinGym scores in every matched comparison from 8B to 64B tokens for both feed-forward families, although these 5-of-6 models have 7--10\% fewer active parameters. At the measured 8B-versus-64B endpoints for 100M--500M MoE models, a 5-of-6 model trained on 8B tokens scores at least as high as a symmetric model trained on 64B tokens, and the gains are largest for activity, binding, expression and organismal-fitness assays. Second, sparse experts lower the pre-training loss frontier and improve fitness prediction in all five ProteinGym function categories, with matching empirical compute-optimal scaling exponents in both families. Used together, the two rules raise mean ProteinGym Spearman correlation by $0.125$ on average over a symmetric dense model of the same scale and training budget, improving every matched comparison. On supervised tasks the two rules also reinforce each other, and low-rank adaptation narrows frozen-probing MoE--Dense differences in both directions, closing the frozen MoE deficits on the three narrow mutational-landscape tasks that show the largest exploratory routing shifts.

To our knowledge, this is the first controlled study of encoder/decoder allocation and sparse experts in encoder-decoder PLMs across multiple model scales and data budgets. Our contributions are as follows:
\begin{itemize}
    \item \textbf{Encoder-heavy allocation is a data-efficiency lever.} With a fixed layer budget, a 5-of-6 split improves decoder-based zero-shot fitness prediction in every matched comparison from 8B to 64B tokens (mean Spearman $+0.068$ for Dense and $+0.090$ for MoE) with fewer active parameters, matching symmetric 100M--500M MoE models trained on 8$\times$ more tokens at the measured 8B-versus-64B endpoints. After adaptation, it performs on par with the symmetric split on supervised tasks.
    \item \textbf{Sparse experts improve fitness prediction across protein properties.} MoE lowers the pre-training loss frontier, improves ProteinGym scores in 95\% of matched comparisons over 8B--64B tokens (mean $+0.056$) and in every function category, and shares the dense family's empirical scaling exponents under the active-parameter compute proxy.
    \item \textbf{The two levers are complementary, and adaptation compresses frozen-probing gaps.} Encoder-heavy allocation strengthens the supervised advantage of MoE on most tasks. LoRA improves over frozen probing in 94\% of paired evaluations and compresses frozen MoE--Dense differences in both directions, closing frozen MoE deficits on the three mutational-landscape tasks that show the largest exploratory routing shifts.
    \item \textbf{A training recipe} for dense and MoE encoder-decoder PLMs, covering attention normalization, shared experts and router balancing.
\end{itemize}

\section{Study Design}
\label{sec:design}

\paragraph{Architecture and pre-training.}
We train encoder-decoder Transformers on UniRef100~\citep{suzek2007uniref} with a denoising objective that predicts corrupted spans. After de-duplication and filtering to sequences of at most 1,000 residues, the corpus holds 137B tokens packed to length 1,024 with sequence-aware attention boundaries, so every budget is at most one pass over the data. The grid contains four nominal scales (100M, 250M, 500M and 1B), three allocations (symmetric, 4-of-6 and 5-of-6), two feed-forward families (Dense and MoE) and five nominal token budgets (8B, 16B, 32B, 64B and 128B), for 120 configurations. Appendix~\ref{app:training} reports the pre-training design experiments and hyperparameters that complement the grid.

Allocation names give the fraction of a fixed total layer budget assigned to the encoder, rounded to whole layers (Table~\ref{tab:architecture}); 4-of-6 is the 2:1 split used by Ankh~\citep{elnaggar2023ankh}. Within a scale, hidden width, feed-forward width and head count are fixed; for the three smaller scales these follow T5 v1.1 Small, Base and Large~\citep{raffel2020exploring}. Moving a layer from the decoder to the encoder also removes its cross-attention block, so encoder-heavy models have fewer active parameters. Across scales, depth, width and head count change together; allocation comparisons hold the shape of each row fixed.

\begin{table}[t]
\caption{Architecture grid. Scale names are nominal labels; layer counts are encoder+decoder, and attention head width is 64 for 100M--500M and 128 for 1B. FFN is the Dense intermediate width; each routed or shared expert uses one quarter of this width, so Dense and MoE models with the same allocation share the same active parameter count (excluding embeddings and the router). Total non-embedding MoE parameters at symmetric allocation are 126M, 567M, 1.55B and 3.23B.}
\label{tab:architecture}
\centering\small
\begin{tabular}{@{}lrrrrrrrrr@{}}
\toprule
 & & & & \multicolumn{3}{c}{Encoder+decoder layers} & \multicolumn{3}{c}{Active parameters (M)} \\
\cmidrule(lr){5-7}\cmidrule(l){8-10}
Scale & Hidden & FFN & Heads & Symmetric & 4-of-6 & 5-of-6 & Symmetric & 4-of-6 & 5-of-6 \\
\midrule
100M & 512 & 1024 & 6 & 8+8 & 11+5 & 13+3 & 44.1 & 41.8 & 40.2 \\
250M & 768 & 2048 & 12 & 12+12 & 16+8 & 20+4 & 198.5 & 189.0 & 179.6 \\
500M & 1024 & 2816 & 16 & 18+18 & 24+12 & 30+6 & 538.5 & 513.3 & 488.1 \\
1B & 1536 & 6144 & 12 & 12+12 & 16+8 & 20+4 & 1019.9 & 982.1 & 944.3 \\
\bottomrule
\end{tabular}
\end{table}

\paragraph{Sparse experts.}
The MoE configuration has \textbf{16 routed experts, top-3 selection, and one additional shared expert} at every encoder and decoder layer. The shared expert is always active and has the same intermediate width as a routed expert, so four experts are active per token while the router selects three. An MoE layer therefore holds 4.25 times the feed-forward parameters of its Dense counterpart at the same per-token width. A sigmoid router uses an auxiliary-loss-free load-balancing bias~\citep{wang2024auxiliary} for selection; the unbiased scores weight the selected outputs, and router z-loss has coefficient $10^{-3}$. Query/key normalization~\citep{dehghani2023scaling} is applied to self-attention and decoder cross-attention. Training uses AdamW with a peak learning rate of $10^{-4}$, cosine decay to $10^{-5}$, weight decay $0.1$, and gradient clipping at $1.0$. Appendix~\ref{app:training} gives the remaining settings.

\paragraph{Evaluation and comparable pairs.}
The supervised suite comprises 18 BioMAP tasks~\citep{chen2024xtrimopglm}, including two residue-level secondary-structure tasks (SSP-Q3/Q8), and three protein--protein interaction (PPI) tasks (Table~\ref{tab:tasks}; protocols in Appendix~\ref{app:evaluation}). Sequence-level probes use pooled encoder representations, pair-input tasks concatenate constituent representations, and SSP uses residue-level representations. Frozen probes are trained on the benchmark training splits with validation-based selection, averaged over four probe seeds, using a two-layer multilayer perceptron (MLP) of hidden width 128 for BioMAP and 640 for PPI (and a linear frozen head for fold classification). Paired supervised analyses cover the 19 sequence- and pair-level tasks across all five budgets (SSP curves appear in Appendix~\ref{app:downstream-compute}), paired LoRA adaptation covers 17 of these tasks (Appendix~\ref{app:lora}), and routing analysis covers the 14 single-sequence tasks (Appendix~\ref{app:routing}). ProteinGym uses no assay-specific training.

Each of the 120 configurations is trained once with its own learning-rate schedule, so our claims rest on paired consistency across scales and budgets. Architectural comparisons pair models at the same nominal scale and training budget on the same task, holding the feed-forward family fixed for allocation contrasts and the allocation fixed for sparsity contrasts. ProteinGym summaries use the 8B--64B scaling-fit range unless noted otherwise. Of the 120 runs, 110 completed at least 95\% of scheduled updates (all 10 incomplete snapshots are Dense runs at 12.5--50\% completion; Table~\ref{tab:budget}); primary comparisons restrict to completed runs, and Appendix~\ref{app:coverage} reports exact pair counts and full-grid sensitivity. For adaptation, each pair compares LoRA with a frozen probe of the same pre-trained weights under the same task metric.

\begin{table}[t]
\caption{Evaluation suite. Supervised tasks are read out from encoder representations with frozen probes, and paired LoRA adaptation covers 17 of them; ProteinGym scores variants with the decoder's conditional likelihood and uses no assay-specific training.}
\label{tab:tasks}
\centering\small
\input{generated/task_suite.tex}
\end{table}

\paragraph{Training recipe.}
Design experiments track per-token convergence and runtime (Table~\ref{tab:recipe}; trajectories in Appendix~\ref{app:training}), selecting a combined configuration that reaches competitive loss at high throughput for every model in the grid.

\begin{table}[t]
\caption{Training-recipe design experiments. Each comparison uses its own stated configuration; the scaling grid uses the combined recipe in Section~\ref{sec:design}. Full curves are in Appendix~\ref{app:training}.}
\label{tab:recipe}
\centering\small
\begin{tabular}{@{}>{\raggedright\arraybackslash}p{.21\textwidth}>{\raggedright\arraybackslash}p{.47\textwidth}>{\raggedright\arraybackslash}p{.25\textwidth}@{}}
\toprule
Component & Experimental observation & Scaling-grid setting \\
\midrule
Expert granularity & Moving from top-2/8 to top-4/16 improves convergence; finer splits trade throughput for smaller gains. & 16 routed experts, top-3, plus shared (four active) \\
Query/key normalization & Applied to self- and cross-attention as a stability safeguard; small-scale throughput cost is about 3\% with unchanged loss. & Encoder and decoder attention \\
Shared expert & Top-1/7 plus shared improves convergence over top-2/8 at the same active expert width. & One always-active expert \\
Router balancing & Expert bias matches no-balancing loss at higher throughput; router z-loss ($10^{-3}$) is retained for numerical stability. & Expert bias; z-loss $10^{-3}$ \\
\bottomrule
\end{tabular}
\end{table}

\section{Encoder-Heavy Allocation Improves Fitness Prediction with Fewer Parameters}
\label{sec:allocation}

\begin{figure}[t]
\centering
\includegraphics[width=\textwidth]{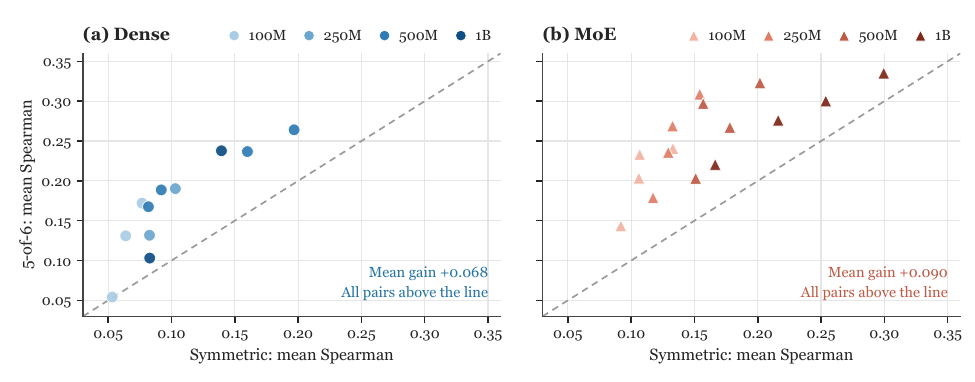}
\caption{Encoder-heavy allocation improves ProteinGym fitness scoring. \textbf{(a)} Dense and \textbf{(b)} MoE compare 5-of-6 against symmetric allocation at the same nominal scale and training budget. Blue circles denote Dense and red triangles MoE models; darker shades mark larger models. Points above the identity line favor encoder-heavy allocation. Both panels use the same axes and signed assay-level Spearman metric.}
\label{fig:allocation}
\end{figure}

\paragraph{Conditional fitness scoring.}
Deep mutational scanning (DMS) assays measure the fitness effects of thousands of variants of a protein, and ranking variants without assay-specific training is a basic step in protein engineering. ProteinGym~\citep{notin2023proteingym} groups its 217 substitution assays into five function categories: activity, binding, expression, organismal fitness and stability. For each assay we compute the Spearman correlation between model scores and measured fitness, and we average the signed correlations equally over assays. A substitution from residue $w_i$ to $m_i$ at position $i$ is scored with the decoder, conditioned on the encoded sequence $x_{-i}$ in which position $i$ is replaced by a sentinel token:
\begin{equation}
s_i=\log p_\theta(m_i\mid x_{-i})-\log p_\theta(w_i\mid x_{-i}).
\label{eq:pg-score}
\end{equation}
This masked-marginal score was introduced for encoder-only PLMs~\citep{meier2021language}; here the decoder computes it. Variants with several substitutions combine the scores of the affected positions (Appendix~\ref{app:pg}). The score therefore uses both the encoder and the decoder, and it measures variant ranking rather than sequence generation.

The 5-of-6 allocation improves ProteinGym scoring in every matched comparison from 8B to 64B tokens, with mean Spearman gains of $+0.068$ for Dense and $+0.090$ for MoE (Figure~\ref{fig:allocation}, Table~\ref{tab:pg-summary}). The 4-of-6 split gives smaller gains of $+0.014$ and $+0.038$. The 5-of-6 gains also remain positive in every 8B--64B pair when partially trained runs are included and under a category-balanced aggregate ($+0.072$ for Dense and $+0.092$ for MoE), and on average under mean absolute correlation (Appendix~\ref{app:pg}). These models keep only three to six decoder layers and have 7--10\% fewer active parameters than their symmetric counterparts (Table~\ref{tab:architecture}). In Equation~\ref{eq:pg-score}, the encoder builds the full-sequence context while the decoder only predicts the masked residue at a single sentinel position, so a shallow decoder suffices once the encoder receives the layers.

\begin{table}[t]
\caption{ProteinGym effects of allocation and sparsity by function category: mean change in signed Spearman correlation over matched 8B--64B pairs, each comparing models of the same scale and budget (Section~\ref{sec:design}). Parentheses give the number of assays per category; the last column reports improved/total matched pairs and share.}
\label{tab:pg-summary}
\centering\small\setlength{\tabcolsep}{3.6pt}
\input{generated/pg_effects.tex}
\end{table}

\paragraph{Allocation as a substitute for data.}
The allocation gain is large compared with the effect of more pre-training. At the measured 8B-versus-64B endpoints for 100M--500M MoE models, a 5-of-6 model trained on 8B tokens scores at least as high as a symmetric model trained on 64B tokens (Figure~\ref{fig:overview}a; $0.144$ vs.\ $0.133$ at 100M, $0.179$ vs.\ $0.154$ at 250M, and nearly tied $0.203$ vs.\ $0.202$ at 500M), so the symmetric model needs about eight times as many training tokens while carrying 7--10\% more active parameters. Under span corruption (15--22\% masked residues, mean span 3), shifting layers to the longer encoder raises per-sequence training FLOPs by 18--29\% across Table~\ref{tab:architecture} shapes (Appendix~\ref{app:scaling}), so an 8$\times$ token reduction still yields roughly 6--6.8$\times$ net training-FLOP savings. In the Dense family, a 5-of-6 model trained on 16B tokens scores at least as high as a symmetric model trained on 128B tokens at 100M and 250M, and on 32B tokens at 500M and 1B (Appendix~\ref{app:pg}). For 100M--500M MoE, the 5-of-6 gain rises from $+0.055$ at 8B tokens to $+0.134$ at 32B and $+0.128$ at 64B, then narrows at 128B across all four scales ($+0.040$, $+0.119$, $+0.087$ at 100M--500M; mean $+0.070$ across the seven matched 128B pairs, positive in six of seven). The sole 128B reversal is 1B MoE, where the wider, shallower 12+12 symmetric model reaches the grid high ($0.355$ against $0.346$ for 5-of-6).

\paragraph{Which protein properties benefit.}
The allocation gain is largest on function- and fitness-related assays (Figure~\ref{fig:overview}b, Table~\ref{tab:pg-summary}). At 5-of-6, mean gains on activity, binding, expression and organismal-fitness assays range from $+0.078$ to $+0.087$ for Dense and from $+0.090$ to $+0.125$ for MoE, while stability assays gain $+0.03$ in both families; on average over matched pairs, 183 of the 217 assays improve for Dense and 179 for MoE. Stability assays also differ in kind: they test short single-domain proteins (median 57.5 residues, against medians of 354--453 in the other four categories).

\section{Sparse Experts Lower the Loss Frontier and Improve Fitness Prediction}
\label{sec:scaling}

\begin{figure}[t]
\centering
\includegraphics[width=\textwidth]{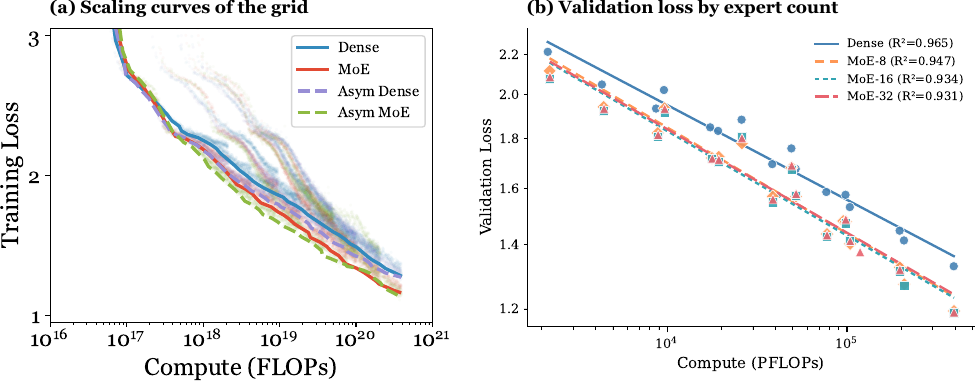}
\caption{Sparse experts lower the pre-training loss frontier. \textbf{(a)} Training loss against compute (FLOPs) across the grid: Dense is blue, MoE red, asymmetric Dense purple, and asymmetric MoE green; faint points are measured training losses and lines summarize each family's empirical lower envelope (asymmetric curves use 5-of-6). \textbf{(b)} Validation loss against compute (PFLOPs) with log-log power-law fits for Dense and MoE models with 8, 16 and 32 experts; every MoE curve lies below Dense.}
\label{fig:pretraining}
\end{figure}

We use the Chinchilla-style parameterization~\citep{hoffmann2022training}
\begin{equation}
\mathcal{L}(N,D)=c+aN^{-\alpha}+bD^{-\beta},
\label{eq:scaling}
\end{equation}
where $N$ is the number of non-embedding active parameters and $D$ is the number of training tokens. Dense and MoE training losses are fitted separately with a Huber objective ($\delta=0.1$) over the four scales and 8B--64B tokens (Table~\ref{tab:fit}); parameter and token counts enter Equation~\ref{eq:scaling} in their original units. Because each family has its own asymptote $c$ and no bootstrap uncertainty intervals are estimated, these coefficients provide an empirical summary of the fitted grid rather than a tight parametric law: the $0.089$-nat difference in $c$ absorbs most of the $0.09$--$0.10$ loss advantage of MoE over Dense ($1.38$ against $1.48$ at the $10^{20}$-FLOP optimum; Figure~\ref{fig:pretraining}a). The gain is not specific to one expert count: MoE models with 8, 16 and 32 experts all lie below Dense in validation loss (Figure~\ref{fig:pretraining}b). Appendix~\ref{app:scaling} shows the individual family curves and allocation-level validation plots.

\begin{table}[t]
\caption{Empirical training-loss scaling fit and implied proxy-compute allocation. \textbf{Top:} family-level Huber fits of Equation~\ref{eq:scaling} to training loss over 8B--64B tokens with separate asymptotes $c$ (point estimates without confidence intervals). \textbf{Bottom:} implied optima under the active-parameter compute proxy $C\approx 6ND$; the $10^{21}$ row extrapolates beyond the fitted grid.}
\label{tab:fit}
\centering\small
\begin{tabular}{@{}lrrrrr@{}}
\toprule
Family & $a$ & $\alpha$ & $b$ & $\beta$ & $c$ \\
\midrule
Dense & 173.5 & 0.295 & 10155 & 0.410 & 0.534 \\
MoE & 187.0 & 0.300 & 11273 & 0.414 & 0.445 \\
\bottomrule
\end{tabular}

\vspace{.6em}
\input{generated/compute_optimal.tex}
\end{table}

\begin{figure}[t]
\centering
\includegraphics[width=\textwidth]{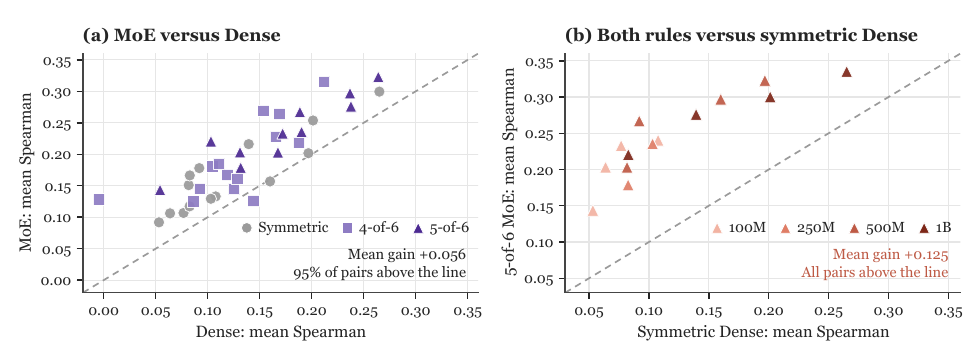}
\caption{Sparse experts improve ProteinGym fitness scoring, and the two rules combine. \textbf{(a)} MoE against Dense at the same allocation, nominal scale and training budget, colored by allocation. \textbf{(b)} 5-of-6 MoE against symmetric Dense at the same scale and budget; darker shades mark larger models. Points above the identity line favor the first model; both panels cover 8B--64B budgets.}
\label{fig:sparsity}
\end{figure}

\paragraph{Compute-optimal allocation.}
Minimizing Equation~\ref{eq:scaling} under the active-parameter compute proxy $C\approx 6ND$~\citep{hoffmann2022training,cheng2024training} gives the empirical summary $N_{\mathrm{opt}}\propto C^{0.58}$ and $D_{\mathrm{opt}}\propto C^{0.42}$ for both families (the proxy exponents are invariant to any constant FLOPs-per-token multiplier, though actual encoder-decoder FLOPs vary with span corruption and allocation; Appendix~\ref{app:scaling}). At $10^{20}$ proxy FLOPs, inside the fitted range, the empirical optimum is 286--294M active parameters trained on 57--58B tokens, about 200 tokens per parameter. Within the fitted regime, sparsity lowers loss at a given proxy compute with matching parameter/data exponents. The exponent is close to the $0.578$ that \citet{cheng2024training} report for causal PLMs and far from their $0.776$ for masked PLMs, so span corruption behaves closer to causal modeling under this proxy. Table~\ref{tab:fit} (bottom) lists the implied allocations.

\paragraph{Fitness prediction.}
MoE also improves conditional fitness scoring: it exceeds Dense in 95\% of matched comparisons over the three allocations and 8B--64B budgets, with a mean Spearman gain of $+0.056$ (Figure~\ref{fig:sparsity}a). The gain grows as layers move to the encoder: $+0.043$ at symmetric allocation, $+0.062$ at 4-of-6 and $+0.064$ at 5-of-6. The MoE gain is broad across all five categories, stability included: $+0.037$ to $+0.052$ at symmetric allocation and $+0.057$ to $+0.071$ at 5-of-6, improving at least 200 of the 217 assays on average (Figure~\ref{fig:overview}b). Training beyond the fitting range continues to help: increasing the budget from 64B to 128B tokens raises ProteinGym scores for nearly all models, by $+0.029$ on average. Allocation, by contrast, has a clearer effect on fitness scoring than on the aggregate loss frontier (Appendix~\ref{app:allocation-scaling}), so the encoder/decoder split is best chosen on downstream evaluations rather than on pre-training loss.

\section{Encoder-Heavy Allocation and Sparsity Are Complementary}
\label{sec:interaction}

\begin{figure}[t]
\centering
\includegraphics[width=\textwidth]{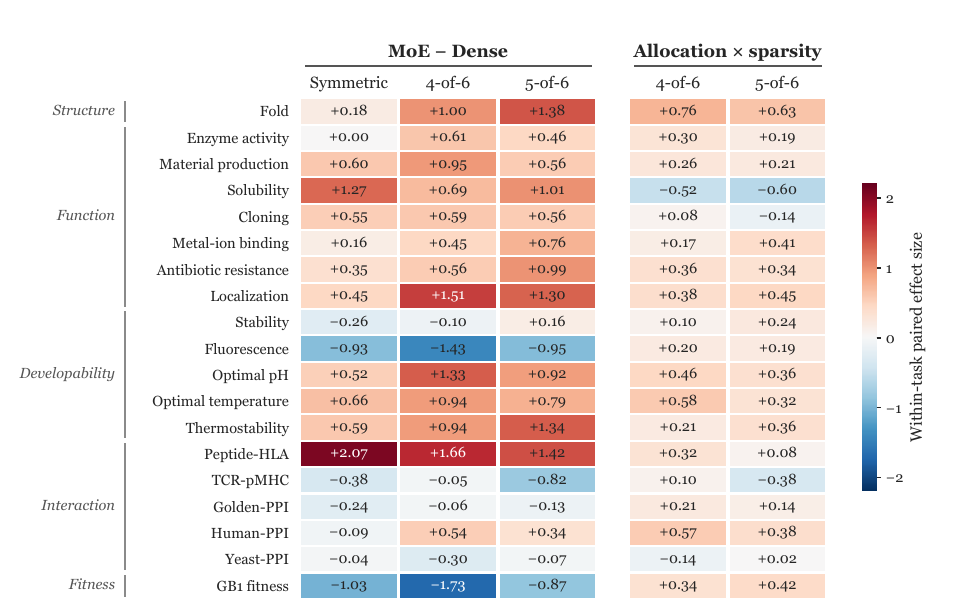}
\caption{Allocation changes the value of sparsity over matched 8B--128B pairs. Left: MoE minus Dense under each allocation. Right: the allocation--sparsity interaction from Equation~\ref{eq:interaction}. Cells show within-task paired effect sizes $d_z=\overline{\Delta}/s(\Delta)$, where $s(\Delta)$ is each allocation's standard deviation across model pairs (so $d_z$ can deepen if dispersion narrows even as the raw gap shrinks; native-unit means are in Appendix~\ref{app:interaction}). Positive values (red) favor MoE (left) or encoder-heavy allocation for MoE relative to Dense (right).}
\label{fig:interaction}
\end{figure}

The two rules add up on ProteinGym: a 5-of-6 MoE model exceeds the symmetric Dense model of the same scale and budget in every matched comparison from 8B to 64B tokens, by $+0.125$ on average in mean Spearman correlation (Figure~\ref{fig:sparsity}b), and likewise in all three available 128B pairs. Under frozen probing alone, 5-of-6 exceeds symmetric on only 6 of 19 tasks for Dense and 8 of 19 for MoE (and ties under LoRA in Section~\ref{sec:adaptation}), so encoder-heavy allocation's standalone advantage is specific to decoder-based fitness scoring. On supervised tasks over 8B--128B budgets, however, encoder-heavy allocation strengthens the transfer advantage of sparsity (Figure~\ref{fig:interaction}): averaged over the 19 sequence- and pair-level tasks, the standardized MoE advantage rises from $+0.23$ at symmetric allocation to $+0.43$ at 4-of-6 and $+0.48$ at 5-of-6, and the number of tasks favoring MoE rises from 12 to 14. At 5-of-6, fold classification gains an average of $+0.0741$ accuracy, with a positive difference in every paired comparison, and function-related tasks such as metal-ion binding and optimal pH also benefit. Appendix~\ref{app:interaction} reports native-unit changes.

To measure whether allocation changes the MoE advantage, define, for task $t$, scale/budget pair $j$, and allocation $a$,
\begin{equation}
I_{t,j}(a)=\bigl(S^{\mathrm{MoE},a}_{t,j}-S^{\mathrm{Dense},a}_{t,j}\bigr)
-\bigl(S^{\mathrm{MoE},\mathrm{sym}}_{t,j}-S^{\mathrm{Dense},\mathrm{sym}}_{t,j}\bigr).
\label{eq:interaction}
\end{equation}
Each interaction combines four models at the same scale and budget: Dense and MoE under symmetric and encoder-heavy allocation. Because Equation~\ref{eq:interaction} takes a difference in differences across families, any additive effect of deepening the encoder shared by Dense and MoE cancels out, isolating how sparsity responds to encoder allocation. For each task we compute $d_t=\overline I_t/s_j(I_{t,j})$ and average $d_t$ equally across tasks, where $s_j$ measures variation over the studied scale/budget pairs.

The task-mean interaction is positive on 17 of 19 tasks for 4-of-6 and 16 of 19 for 5-of-6, with mean standardized effects $+0.250$ and $+0.190$ (exploratory two-sided one-sample $t$-tests over tasks, $p=0.001$ and $p=0.012$; 95\% task-level intervals $[0.117,0.383]$ and $[0.046,0.334]$). Clustering instead by matched scale--budget quadruplets ($n=16$ for 4-of-6, $n=14$ for 5-of-6) to avoid treating correlated tasks on shared models as independent preserves the positive direction in 14/16 quadruplets for 4-of-6 ($t=2.24$, $p=0.041$; raw $p=0.017$) and 10/14 for 5-of-6 ($t=1.73$, $p=0.107$; raw $p=0.031$; Appendix~\ref{app:interaction}). Fold classification illustrates the magnitude: the 4-of-6 and 5-of-6 interactions are $+0.0670$ and $+0.0603$ accuracy. Consistent with ST-MoE's finding that encoder experts specialize much more strongly than decoder experts under span corruption~\citep{zoph2022stmoe}, moving layers to the encoder amplifies the supervised transfer advantage of sparse capacity.

\section{Adaptation Compresses Architectural Gaps Alongside Routing Shifts}
\label{sec:adaptation}

Frozen probing can exaggerate or obscure architectural differences, particularly for sparse models on tasks whose sequences shift expert routing. To test this, we adapt the encoder with LoRA across ranks $\{16,32,64\}$ and learning rates $\{10^{-3},5\!\times\!10^{-4},10^{-4}\}$, selecting the epoch and configuration on validation data and comparing test scores with frozen probing of the same model on the same metric (Appendix~\ref{app:evaluation}).

\begin{figure}[t]
\centering
\includegraphics[width=\textwidth]{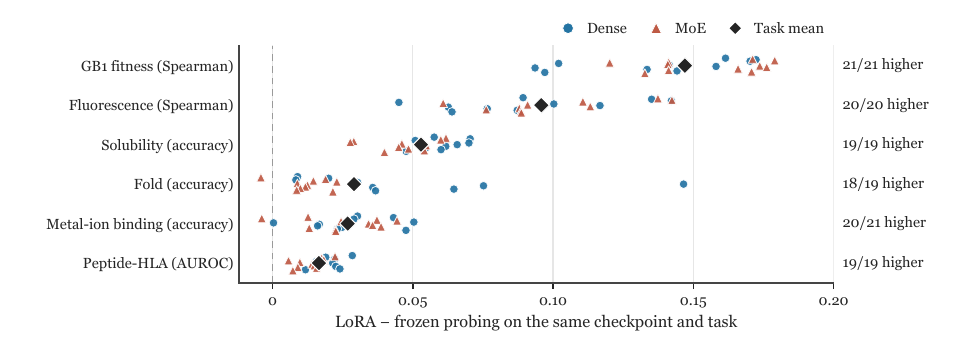}
\caption{LoRA increases performance across six protein tasks. Each point compares adaptation with frozen probing of the same pre-trained model on the same task and metric; diamonds are task means. Dense and MoE models span all three allocations. Axes retain native task units; point dispersion shows variation across model configurations.}
\label{fig:lora}
\end{figure}

LoRA improves over frozen probing in 94\% of paired evaluations across 17 tasks (Table~\ref{tab:lora-tasks}; per-model matrices in Appendix~\ref{app:lora}). The largest gains occur on three mutational-landscape regression tasks where frozen probing is weakest: GB1 fitness ($+0.147$ Spearman), fluorescence ($+0.096$) and stability ($+0.088$), followed by solubility ($+0.053$ accuracy), each improving in every paired comparison (Figure~\ref{fig:lora}). After adaptation, 5-of-6 and symmetric models perform similarly on supervised tasks: 5-of-6 scores higher in 24 of 48 matched pairs across 14 tasks, and task means stay within $\pm 0.008$ on all six densely evaluated tasks (individual pairs span $-0.019$ to $+0.022$; Appendix~\ref{app:lora}).

\begin{table}[t]
\caption{LoRA gains over frozen probing by task. The 17 tasks cover all paired evaluations, 94\% of which improve; each pair uses the same pre-trained model and task metric. Improved counts the pairs in which LoRA scores higher, and Change is the mean difference in native units. Figure~\ref{fig:lora} shows the six tasks with the most model comparisons.}
\label{tab:lora-tasks}
\centering\small\setlength{\tabcolsep}{5pt}
\input{generated/lora_per_task_wide.tex}
\end{table}

\paragraph{Exploratory routing shift and bidirectional LoRA compression.}
We compare encoder expert use on downstream test sequences (up to 1,000 per task) against a pre-training reference of 2,000 packed UniRef100 rows. For each of 53 MoE checkpoints, top-3 selections over the 16 routed experts (excluding the shared expert) are pooled across encoder layers to compute base-two Jensen--Shannon divergence $\operatorname{JS}(P,Q)$ (Appendix~\ref{app:routing}). Because pooling expert indices across layers is not permutation-invariant across layers, we also verify permutation-invariant layer-averaged $\frac{1}{L}\sum_\ell \operatorname{JS}(P_\ell,Q_\ell)$ on the seven archived per-layer symmetric MoE checkpoints ($r=0.82$ with the 53-profile pooled score) and on 1B-64B across all three allocations (Appendix~\ref{app:routing}). Encoder routing entropy ranges from 2.754 to 3.857 bits across the 53 profiles with every encoder expert receiving at least 1\% of uniform load, so shifts reflect redistributed use rather than inactive experts.

\begin{figure}[t]
\centering
\includegraphics[width=\textwidth]{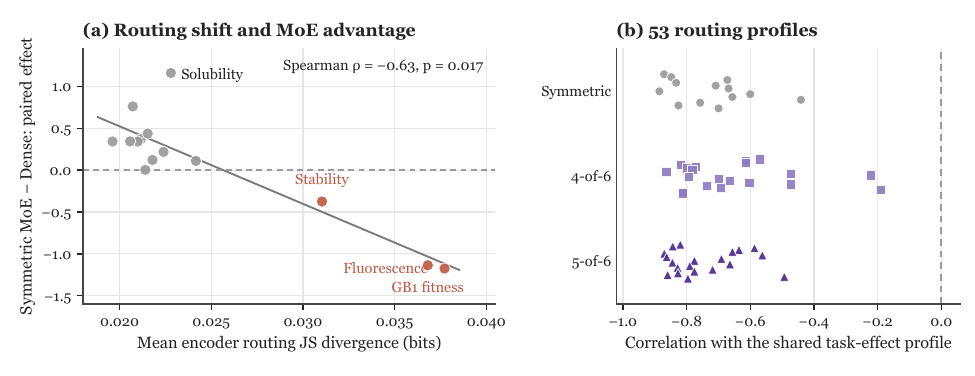}
\caption{Exploratory routing shift and downstream transfer. \textbf{(a)} Each point is one of 14 single-sequence tasks: mean pooled encoder routing Jensen--Shannon (JS) divergence over 53 model profiles versus the task's standardized symmetric MoE--Dense difference over matched 8B--64B pairs (Appendix~\ref{app:routing}); the three narrow mutational-landscape tasks with the largest shift are in red. \textbf{(b)} Each model's routing profile is correlated with the same task-effect vector (not 53 independent tests); all 53 correlations are negative.}
\label{fig:routing}
\end{figure}

Routing shift is largest on the exact three narrow mutational-landscape tasks that gain most from LoRA, GB1 fitness, fluorescence and stability, and these are the only ones of the 14 single-sequence tasks where symmetric MoE trails Dense under frozen probing (Figure~\ref{fig:routing}a); on the other 11 tasks MoE matches or exceeds Dense. Across all 14 tasks, larger shifts accompany smaller MoE advantages both in the 53-profile pooled metric (Spearman $\rho=-0.63$, $p=0.017$; exact permutation $p=0.019$; negative across all 53 profiles sharing that task vector in Figure~\ref{fig:routing}b) and in layer-averaged JS (7 symmetric checkpoints: $r=-0.74$, $\rho=-0.60$, $p=0.025$; 1B-64B allocations: $\rho=-0.53$ to $-0.71$, all $p<0.05$). Excluding those three high-shift tasks removes any linear or rank trend among the remaining 11 broader proteome tasks ($r=-0.01$, $\rho=-0.23$, $p=0.50$; layer-averaged $\rho=-0.19$, $p=0.57$), so this exploratory association reflects a regime contrast between narrow mutational landscapes and broader proteome tasks rather than a smooth monotone predictor across all tasks. Under matched LoRA adaptation (pooling allocations; Appendix~\ref{app:lora}), differences compress in \emph{both} directions: frozen MoE deficits close on GB1 fitness ($-0.024$ to $-0.002$, $n=10$), fluorescence ($-0.010$ to $-0.002$, $n=10$) and stability ($-0.003$ to $+0.029$, $n=3$), while frozen MoE advantages likewise shrink on fold ($+0.055$ to $+0.019$, $n=9$, where adaptation also switches from a linear to a 128-wide MLP head), solubility ($+0.015$ to $+0.004$, $n=9$), metal-ion binding ($+0.007$ to $+0.005$, $n=9$) and peptide-HLA ($+0.005$ to $0.000$, $n=8$).

\section{Practical Recommendations}
\label{sec:recommendations}

The results translate into concrete choices for training encoder-decoder PLMs within the studied range of 40M to 1B active parameters.
\begin{itemize}
    \item \textbf{Allocate most layers to the encoder.} For conditional variant scoring and encoder representation tasks, a 5-of-6 split improves ProteinGym scoring in every matched comparison from 8B to 64B tokens with fewer active parameters and preserves adapted supervised performance, matching symmetric 100M--500M MoE models trained on 8$\times$ more tokens at the 8B-versus-64B endpoints.
    \item \textbf{Use shared-plus-routed experts.} Sixteen routed experts with top-3 selection, one shared expert, bias-based balancing and query/key normalization give a stable recipe whose loss frontier lies below Dense; across 8, 16 and 32 experts, MoE likewise lowers validation loss relative to Dense (Figure~\ref{fig:pretraining}b).
    \item \textbf{Size models and data with the dense proxy rule.} Within the fitted 8B--64B regime, sparsity leaves the empirical active-parameter scaling summary unchanged at $N_{\mathrm{opt}}\propto C^{0.58}$ under $C\approx 6ND$ (roughly 290M active parameters on 57--58B tokens at $10^{20}$ proxy FLOPs).
    \item \textbf{Select allocation on downstream evaluations.} Allocation changes fitness scoring more than it changes pre-training loss, so the loss curve alone does not identify the best split.
    \item \textbf{Compare sparse and dense models after adaptation.} Frozen probes can widen MoE--Dense differences in either direction, particularly on narrow mutational-landscape tasks with large exploratory routing shifts; LoRA adaptation compresses both deficits and advantages.
\end{itemize}

\section{Related Work}
\label{sec:related}

\paragraph{Encoder/decoder allocation.}
T5~\citep{raffel2020exploring} established encoder-decoder transfer learning; text studies show architectural optima depend on objective and fine-tuning~\citep{wang2022architecture}, and asymmetric splits pay off in translation~\citep{kasai2021deep} and Gemma adaptations~\citep{zhang2025t5gemma}, while \citet{tay2021scale} vary depth and width rather than redistributing a fixed layer budget. For proteins, Ankh~\citep{elnaggar2023ankh} tested four splits of 72 layers at one scale and chose 2:1 (our 4-of-6); we extend this across four scales and five budgets, add decoder-based fitness scoring, and measure allocation--MoE interactions.

\paragraph{Scaling and sparse experts.}
Scaling laws relate pre-training loss and downstream predictability to parameters, data and compute~\citep{kaplan2020scaling,hoffmann2022training,ruan2024observational}, including under data repetition~\citep{muennighoff2023scaling}, discrete diffusion~\citep{vonrutte2026scaling} and routed sparsity~\citep{clark2022unifiedscalinglawsrouted,krajewski2024scaling}. Sparse experts scaled across language and vision via GShard, Switch, V-MoE and ST-MoE~\citep{lepikhin2020gshard,fedus2022switch,riquelme2021scaling,zoph2022stmoe}; finer experts~\citep{krajewski2024scaling}, shared experts~\citep{dai2024deepseekmoeultimateexpertspecialization} and MoE compression~\citep{he2025towards} further target sparse efficiency. Unlike OLMoE on text~\citep{muennighoff2024olmoe}, finer and shared experts both aid convergence here (Table~\ref{tab:recipe}). For proteins, \citet{cheng2024training} fit laws for masked and causal PLMs, xTrimoPGLM scales to 100B~\citep{chen2024xtrimopglm}, and AIDO.Protein~\citep{sun2024aido} and ProGen3~\citep{bhatnagar2025progen3} adopt sparse experts.

\paragraph{Transfer, PLM scaling and evaluation.}
Sparse models can pre-train well yet overfit small fine-tuning tasks~\citep{zoph2022stmoe}, with stronger encoder than decoder specialization under span corruption. Routing weights encode input structure~\citep{li2025moee}; we analyze exploratory encoder routing shifts alongside LoRA adaptation. Prior PLM scaling studies vary size and data at fixed architecture~\citep{hesslow2022rita,serrano2024compute,cheng2024training} or examine data diversity and saturation~\citep{fournier2024amplify,spinner2025saturation,catrina2026reverse}; ProtT5, ProstT5 and BioT5~\citep{elnaggar2020prottrans,heinzinger2024bilingual,pei2023biot5} established encoder-decoder PLMs, while ESM-2, ESM~C and ESM3~\citep{lin2023esm2,esmc2024,hayes2025esm3} serve as external references (Appendix~\ref{app:baselines}), alongside bidirectional genomic architectures~\citep{schiff2024caduceus} and reinforcement-learning protein design~\citep{wang2026proteinzero}. PEER~\citep{xu2022peer} and ProteinGym~\citep{notin2023proteingym} benchmark transfer and zero-shot scoring~\citep{meier2021language,notin2022tranception}, parameter-efficient tuning beats frozen probes~\citep{houlsby2019parameter,hu2022lora,schmirler2024finetuning}, and split overlap affects absolute scores~\citep{pmlr-v261-hermann24a,szymborski2026flaw}, so we hold splits and metrics fixed within each task.

\section{Conclusion}

For encoder-decoder PLMs trained on limited protein data, two capacity-allocation rules pay off. Giving five-sixths of a fixed layer budget to the encoder improves decoder-based fitness prediction with fewer active parameters and matches symmetric 100M--500M MoE models trained on eight times more tokens at the measured 8B-versus-64B endpoints. Sparse experts lower the loss frontier and improve fitness prediction across all five function categories while sharing the dense family's empirical scaling exponents. Used together over 8B--64B tokens, they raise zero-shot fitness prediction by $0.125$ on average over symmetric Dense, strengthen supervised MoE transfer, and pair cleanly with LoRA adaptation.

\paragraph{Scope and limitations.}
Three boundaries frame these conclusions (Appendix~\ref{app:scope}). First, we evaluate single-sentinel conditional fitness scoring and encoder representation tasks rather than multi-token sequence generation or sequence-to-structure translation; tasks requiring a deep autoregressive decoder may favor a larger decoder budget. Second, each of the 120 grid cells is a single pre-training run at fixed peak learning rate $10^{-4}$ (110 of 120 completed $\ge 95\%$ of updates; 1B also changes layer and head geometry), so conclusions rely on paired consistency across scales and budgets rather than multi-seed pre-training variance. Third, pre-training code and model checkpoints are not released with this preprint; all evaluation grids and summary statistics accompany the paper in machine-readable form.
\label{main-text-end}

\subsubsection*{Broader Impact Statement}
This study analyzes protein sequence models on public benchmarks and does not release designed sequences or human data; downstream protein engineering applications require appropriate biosafety review and experimental validation.

\subsubsection*{Reproducibility Statement}
\label{sec:reproducibility}
The appendices detail the architecture grid, routing and optimization settings, evaluation protocols, pairing rules and statistical units. Machine-readable CSV tables covering the ProteinGym grid, probing scores, downstream compute trajectories, LoRA pairs and routing summaries accompany this preprint as ancillary files.

\bibliographystyle{tmlr}
\bibliography{main,refs-extra,refs-added,refs-tmlr}

\clearpage
\appendix
\raggedbottom
\input{appendix.tex}
\end{document}

%% file: generated/task_suite.tex
\begin{tabular}{@{}>{\raggedright\arraybackslash}p{.18\textwidth}>{\raggedright\arraybackslash}p{.54\textwidth}>{\raggedright\arraybackslash}p{.22\textwidth}@{}}
\toprule
Group & Tasks (metric) & Readout \\
\midrule
Structure & SSP-Q3, SSP-Q8 (residue Acc.); Fold (Acc.) & Encoder representation \\
Function & Antibiotic resistance (Acc.), Cloning (AUROC), Enzyme activity (Pearson), Localization (Acc.), Material production (AUROC), Metal-ion binding (Acc.), Solubility (Acc.) & Encoder representation \\
Fitness and developability & Fluorescence (Spearman), GB1 fitness (Spearman), Optimal pH (Spearman), Optimal temperature (Pearson), Stability (Spearman), Thermostability (MCC) & Encoder representation \\
Interaction & Golden-PPI (AUROC), Human-PPI (Acc.), Peptide-HLA (AUROC), TCR-pMHC (AUROC), Yeast-PPI (Acc.) & Encoder representation \\
Zero-shot fitness & ProteinGym: 217 DMS assays in five function categories (Spearman) & Decoder likelihood \\
\bottomrule
\end{tabular}

%% file: generated/pg_effects.tex
\begin{tabular}{@{}llrrrrrrr@{}}
\toprule
Comparison & Within & Activity & Binding & Expression & Org.\ fitness & Stability & All & Pairs \\
 & & (43) & (13) & (18) & (77) & (66) & (217) & improved \\
\midrule
5-of-6 vs.\ symmetric & Dense & +0.083 & +0.080 & +0.078 & +0.087 & +0.030 & +0.068 & 11/11 (100\%) \\
 & MoE & +0.116 & +0.090 & +0.098 & +0.125 & +0.031 & +0.090 & 16/16 (100\%) \\
\addlinespace
4-of-6 vs.\ symmetric & Dense & +0.027 & +0.018 & +0.020 & +0.017 & +0.000 & +0.014 & 10/13 (77\%) \\
 & MoE & +0.053 & +0.049 & +0.044 & +0.046 & +0.014 & +0.038 & 14/16 (88\%) \\
\addlinespace
MoE vs.\ Dense & Symmetric & +0.039 & +0.040 & +0.037 & +0.039 & +0.052 & +0.043 & 13/14 (93\%) \\
 & 4-of-6 & +0.060 & +0.071 & +0.059 & +0.062 & +0.061 & +0.062 & 13/14 (93\%) \\
 & 5-of-6 & +0.065 & +0.066 & +0.060 & +0.071 & +0.057 & +0.064 & 11/11 (100\%) \\
\bottomrule
\end{tabular}

%% file: generated/compute_optimal.tex
\begin{tabular}{@{}lrrrrrr@{}}
\toprule
 & \multicolumn{3}{c}{Dense} & \multicolumn{3}{c}{MoE} \\
\cmidrule(lr){2-4}\cmidrule(l){5-7}
Compute (FLOPs) & $N_{\mathrm{opt}}$ & $D_{\mathrm{opt}}$ & Tokens/param. & $N_{\mathrm{opt}}$ & $D_{\mathrm{opt}}$ & Tokens/param. \\
\midrule
$10^{19}$ & 77M & 22B & 280 & 75M & 22B & 294 \\
$10^{20}$ & 294M & 57B & 192 & 286M & 58B & 204 \\
$10^{21}$ & 1.12B & 148B & 132 & 1.09B & 153B & 141 \\
\bottomrule
\end{tabular}

%% file: generated/lora_per_task_wide.tex
\begin{tabular}{@{}llrr@{\hspace{2em}}llrr@{}}
\toprule
Task & Metric & Improved & Change & Task & Metric & Improved & Change \\
\cmidrule(r{2em}){1-4}\cmidrule{5-8}
Antibiotic resistance & Acc. & 9/9 & +0.0078 & Metal-ion binding & Acc. & 20/21 & +0.0268 \\
Cloning & AUROC & 6/6 & +0.0275 & Optimal pH & Spearman & 8/9 & +0.0390 \\
Enzyme activity & Pearson & 8/8 & +0.0161 & Optimal temperature & Pearson & 11/12 & +0.0425 \\
GB1 fitness & Spearman & 21/21 & +0.1470 & Peptide-HLA & AUROC & 19/19 & +0.0165 \\
Fluorescence & Spearman & 20/20 & +0.0958 & Solubility & Acc. & 19/19 & +0.0529 \\
Fold & Acc. & 18/19 & +0.0290 & Stability & Spearman & 8/8 & +0.0878 \\
Human-PPI & Acc. & 2/9 & $-$0.0059 & TCR-pMHC & AUROC & 3/3 & +0.0015 \\
Localization & Acc. & 10/10 & +0.0405 & Yeast-PPI & Acc. & 4/6 & +0.0443 \\
Material production & AUROC & 4/4 & +0.0188 &  &  &  &  \\
\bottomrule
\end{tabular}

%% file: appendix.tex
\section{Model and Training Configuration}
\label{app:training}

\subsection{Architecture grid}
Table~\ref{tab:architecture} specifies the model shapes. Scale names (100M--1B) are nominal labels; exact non-embedding active parameter counts span 40.2M to 1,019.9M (excluding embeddings and the $16H$ router weights per MoE layer). Attention uses standard multi-head attention with head width $d_{\mathrm{kv}}=64$ for 100M--500M (matching T5 v1.1 Small, Base and Large) and $d_{\mathrm{kv}}=128$ for 1B. Within each nominal scale, hidden width, feed-forward width and head count are fixed while the encoder/decoder allocation changes. Reallocating decoder cross-attention layers changes the exact parameter count, so comparisons are indexed by their nominal scale and shape configuration. Across scales, depth, width and head count change together. Total non-embedding MoE parameters at symmetric allocation are approximately 126M, 567M, 1.55B and 3.23B (2.9--3.2$\times$ active parameters).

The pre-training corpus starts from 412M UniRef100 sequences, filtered to exclude sequences longer than 1,000 residues and de-duplicated before offline packing to length 1,024 with \texttt{<EOS>} separators ($>98\%$ packing density; 137M packed rows, 137B tokens) and sequence-aware attention boundaries. The models use rotary position embeddings, RMSNorm, SwiGLU feed-forward layers without linear bias, dropout $0.0$, and embedding gradient scaling of $0.1$. Training uses AdamW, peak learning rate $10^{-4}$, minimum learning rate $10^{-5}$, cosine decay, $(\beta_1,\beta_2)=(0.9,0.95)$, weight decay $0.1$, gradient clipping at $1.0$, and bfloat16 precision on NVIDIA H200 GPUs (tensor parallelism for Dense; expert parallelism for MoE; these parallelism settings affect runtime only). For the symmetric MoE runs, each update processes 524,288 tokens at all four scales.

\subsection{Expert configuration and stabilization}

For routed expert $i$, let $s_i(x)=\operatorname{sigmoid}(r_i(x))$ and let $b_i$ be its load-balancing bias. The selected set is $K(x)=\operatorname{Top3}(s(x)+b)$. The bias affects expert selection; the unbiased scores are normalized over the selected experts as $g_i(x)=s_i(x)/\sum_{j\in K(x)}s_j(x)$ to weight the routed outputs. The shared expert contributes for every input token:
\begin{equation}
\operatorname{MoE}(x)=E_{\mathrm{shared}}(x)+\sum_{i\in K(x)}g_i(x)E_i(x).
\end{equation}
There are 16 routed experts plus one shared expert, dispatched via dropless token-choice AllToAll with Grouped GEMM. The routed and shared intermediate widths each equal $d_{\mathrm{ff}}/4$, making three routed experts plus the shared expert active per token. Router z-loss uses coefficient $10^{-3}$; the auxiliary load-balancing loss is disabled. Load balancing instead adjusts the selection bias by $\pm 0.001$ per global batch from the sign of the token-load deviation, following the auxiliary-loss-free approach~\citep{wang2024auxiliary}. This bias is not an additional gradient-trained gating weight.

Query/key normalization~\citep{dehghani2023scaling} is applied to encoder/decoder self-attention and decoder cross-attention. The following design experiments examine expert granularity, normalization, shared experts, and load balancing through token-based and runtime-based views of convergence. Each experiment specifies its expert configuration; the scaling grid uses the 16-routed-plus-one-shared configuration above.

\subsection{Expert granularity}
\label{app:granularity}

\begin{figure}[H]
\centering
\includegraphics[width=.32\textwidth]{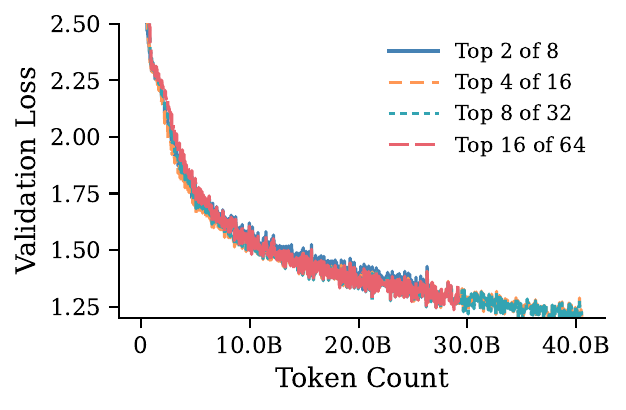}
\includegraphics[width=.32\textwidth]{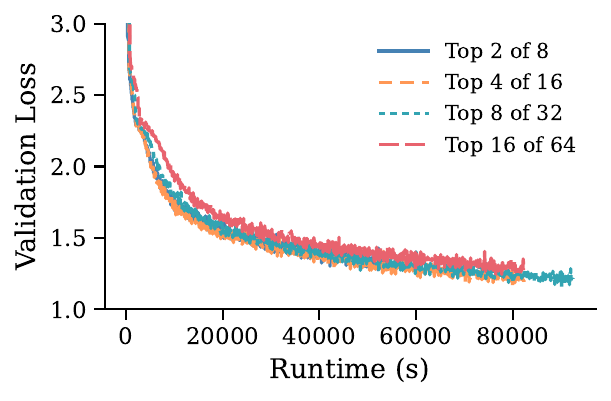}
\includegraphics[width=.32\textwidth]{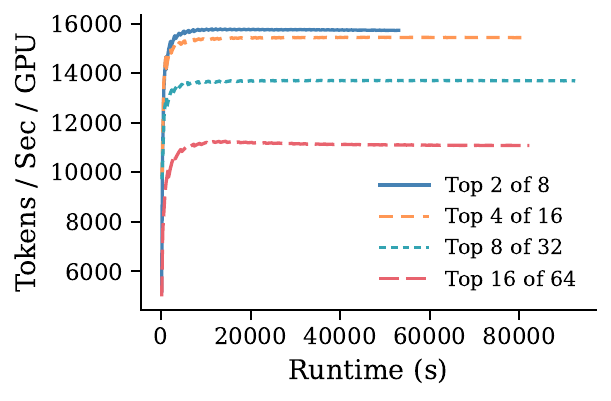}
\caption{Expert-granularity ablation. Left to right: validation loss versus tokens, validation loss versus runtime, and token throughput versus runtime. Increasing both the expert count and top-$k$ while reducing expert width holds the active feed-forward width fixed. The curves show the convergence and throughput trade-off across the four granularities.}
\label{fig:granularity}
\end{figure}

Fine-grained experts improve convergence while preserving the active feed-forward width. Doubling the number of routed experts and the number selected per token, while halving each expert's intermediate width, gives the sequence top-2 of 8, top-4 of 16, top-8 of 32, and top-16 of 64. Figure~\ref{fig:granularity} shows that the move from top-2 of 8 to top-4 of 16 improves validation loss, with smaller gains at higher granularity and a throughput trade-off. Figure~\ref{fig:pretraining}b places the 8-, 16-, and 32-expert variants alongside Dense in the pre-training compute view. Together, these measurements motivate a moderate expert granularity for the scaling study.

\subsection{Query/key normalization}
\label{app:qknorm}

\begin{figure}[H]
\centering
\includegraphics[width=.32\textwidth]{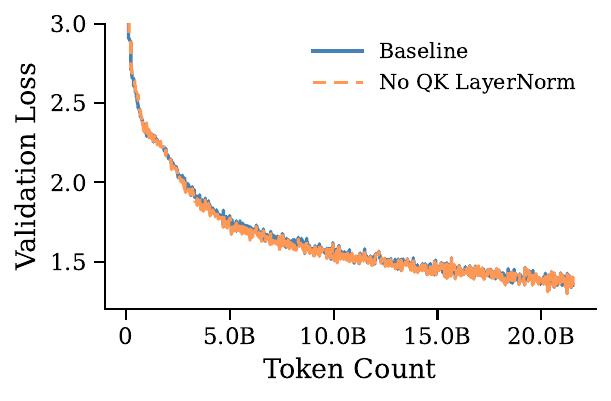}
\includegraphics[width=.32\textwidth]{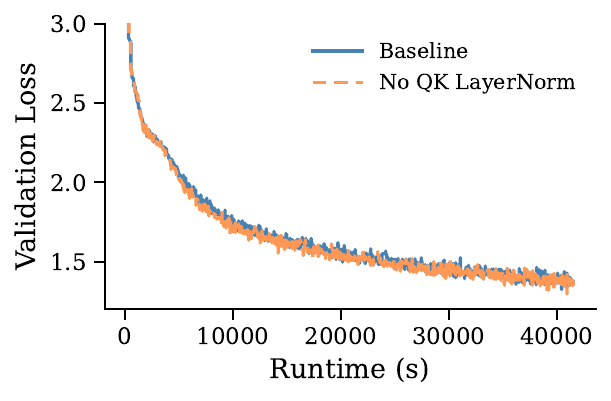}
\includegraphics[width=.32\textwidth]{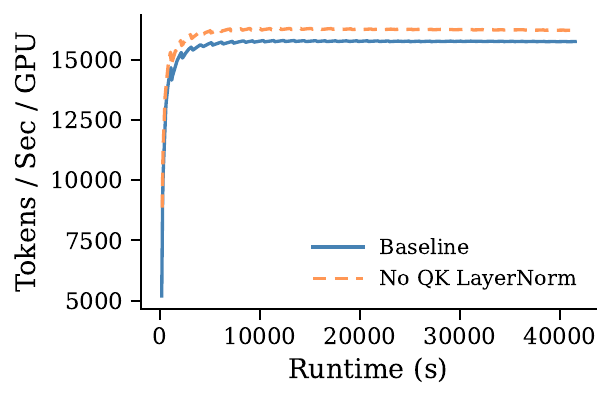}
\caption{QK LayerNorm ablation at peak learning rate $10^{-4}$. Left to right: validation loss versus tokens, validation loss versus runtime, and token throughput versus runtime. The small-scale comparison measures convergence and throughput with and without query/key normalization.}
\label{fig:qknorm}
\end{figure}

Query/key normalization is applied to both self-attention and decoder cross-attention as a stability safeguard across asymmetric and larger models. In the small-scale design experiment at peak learning rate $10^{-4}$, both settings converge to matching loss, and removing normalization increases throughput by approximately 3\% (Figure~\ref{fig:qknorm}). The small-scale timing comparison therefore quantifies the overhead of retaining query/key normalization throughout the main grid.

\subsection{Shared experts and load balancing}

\begin{figure}[H]
\centering
\includegraphics[width=.48\textwidth]{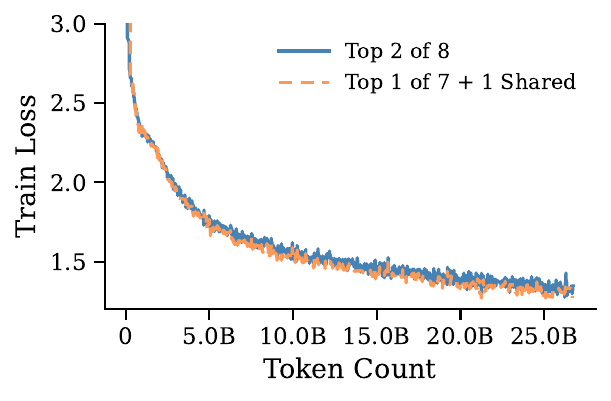}
\includegraphics[width=.48\textwidth]{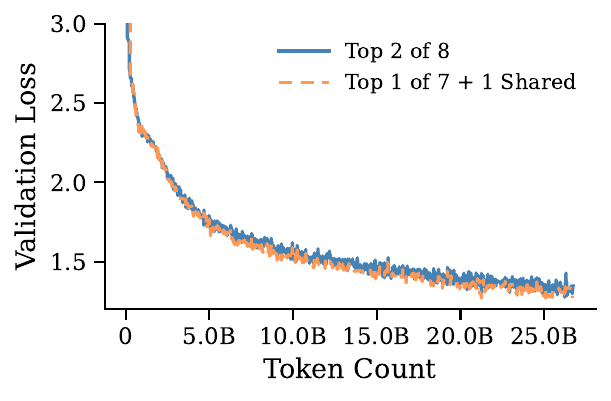}
\par\smallskip
\includegraphics[width=.48\textwidth]{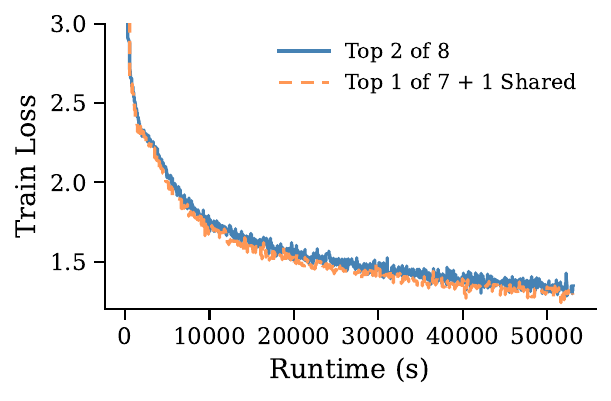}
\includegraphics[width=.48\textwidth]{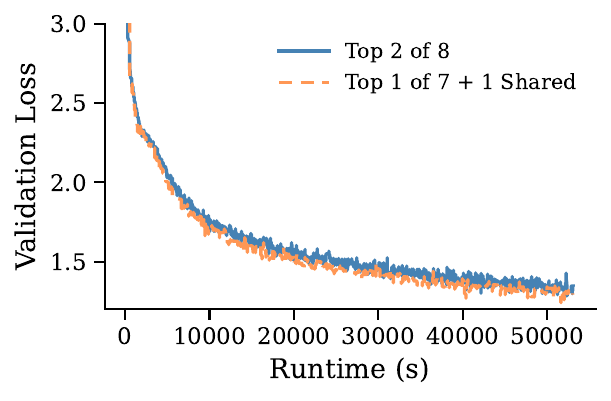}
\caption{Shared-expert ablation with two equally sized experts active: top-2 of eight routed experts versus top-1 of seven routed experts plus one shared expert. Columns show training and validation loss; rows show loss versus tokens and runtime. This ablation uses eight experts; the scaling study uses the configuration in Section~\ref{sec:design}.}
\label{fig:shared}
\end{figure}

A shared expert improves convergence in the controlled eight-expert comparison in Figure~\ref{fig:shared}. Both settings activate two equally sized experts per token: either two routed experts, or one routed expert and one shared expert. Training and validation trajectories show the benefit in both tokens processed and runtime. This differs from OLMoE, which did not find shared experts helpful for text models~\citep{muennighoff2024olmoe}.

\begin{figure}[H]
\centering
\includegraphics[width=.48\textwidth]{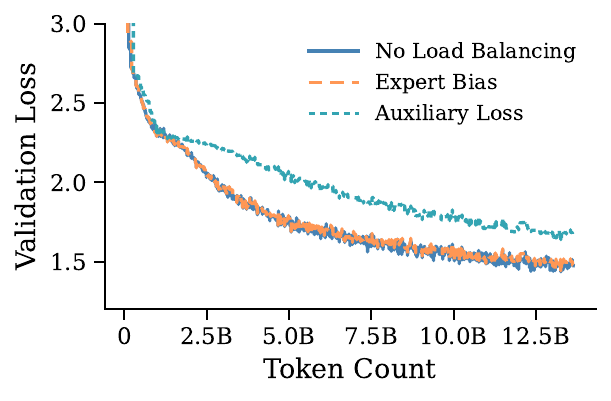}
\includegraphics[width=.48\textwidth]{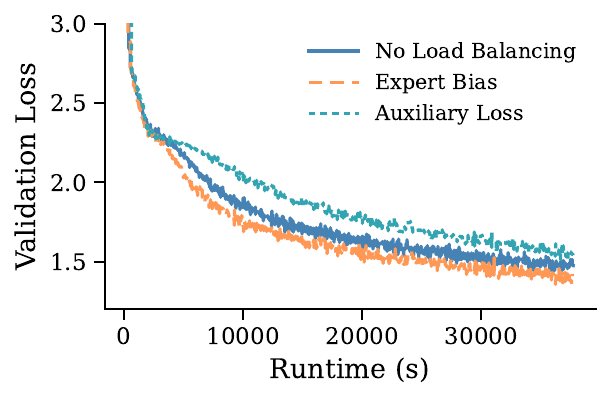}
\par\smallskip
\includegraphics[width=.48\textwidth]{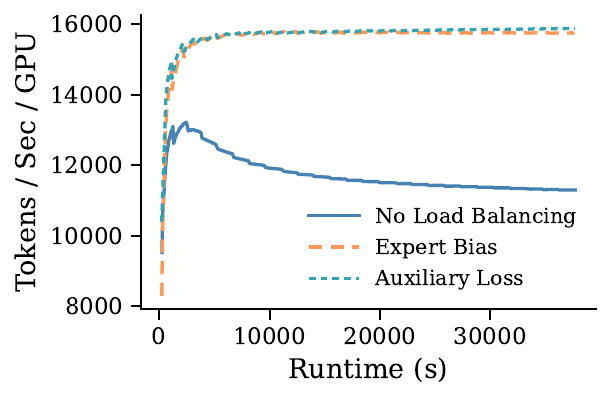}
\includegraphics[width=.48\textwidth]{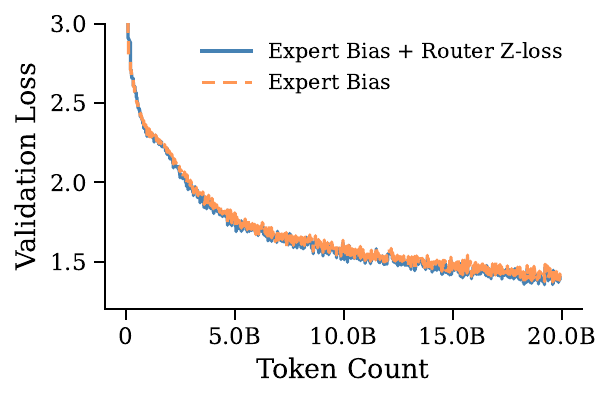}
\caption{Routing-design ablations. Top: validation loss versus tokens and runtime for three load-balancing strategies. Bottom: token throughput versus runtime for the same strategies, and validation loss with and without router z-loss.}
\label{fig:routing-design}
\end{figure}

Expert-bias balancing combines competitive per-token convergence with high throughput (Figure~\ref{fig:routing-design}). The comparison uses no balancing, expert bias, and an auxiliary balancing loss with coefficient $0.01$. Without balancing, per-token convergence remains competitive but fewer tokens are processed per unit time. The auxiliary loss maintains throughput while increasing validation loss relative to expert bias. A separate router z-loss comparison supports coefficient $10^{-3}$. These measurements motivate the expert-bias and z-loss settings in the final recipe.

\subsection{Dense--MoE training efficiency}
\label{app:training-efficiency}

\begin{figure}[H]
\centering
\includegraphics[width=.48\textwidth]{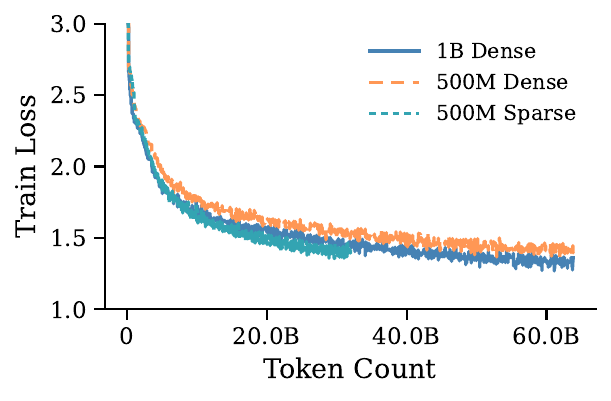}
\includegraphics[width=.48\textwidth]{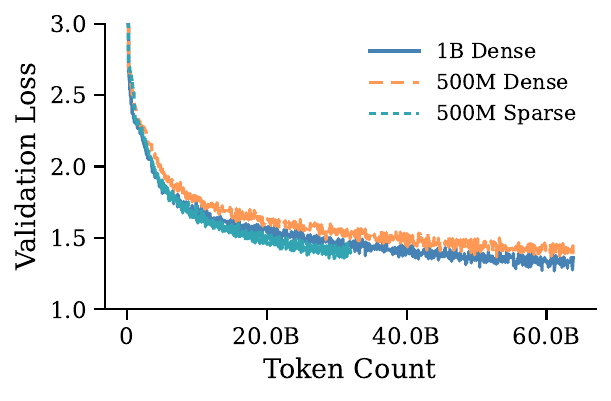}
\par\smallskip
\includegraphics[width=.48\textwidth]{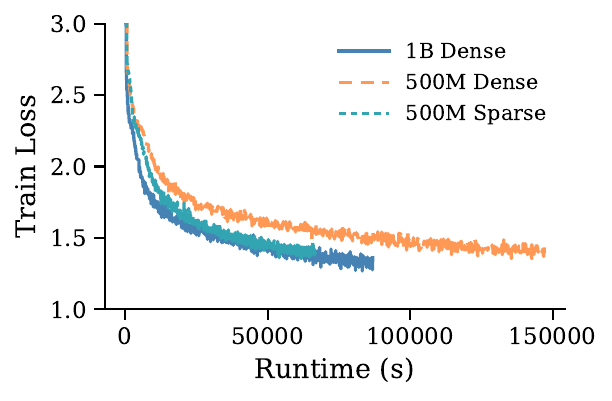}
\includegraphics[width=.48\textwidth]{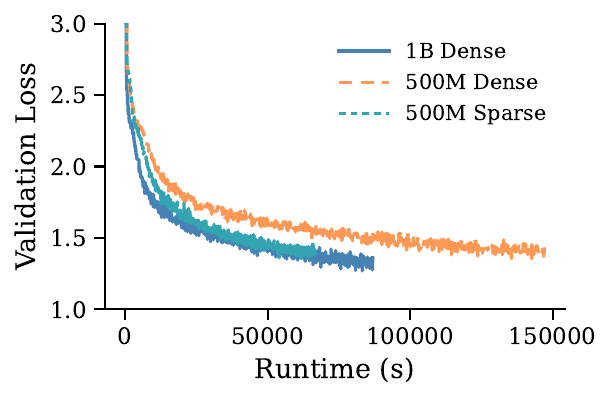}
\caption{Dense--MoE training efficiency on 16 H200 GPUs. Columns show training and validation loss; rows show loss versus tokens and runtime. The MoE uses 500M active parameters, 1.6B total parameters, and top-2 of 8 experts. Dense 500M and Dense 1B are trained for 64B tokens; MoE is trained for 32B tokens.}
\label{fig:training-efficiency}
\end{figure}

Sparse capacity accelerates per-token convergence in the eight-expert comparison (Figure~\ref{fig:training-efficiency}). At matched token budgets, MoE obtains lower validation loss than 500M Dense and tracks the 1B Dense curve closely. This experiment compares nominal 500M and 1B Dense models with a MoE model having 500M active and 1.6B total parameters, using top-2 of 8 experts on 16 H200 GPUs. Dense training spans 64B tokens and MoE training spans 32B tokens. The four views report training and validation loss against both tokens and elapsed time, connecting the data-efficiency benefit to the observed runtime in this configuration.

\section{Pre-training Scaling Details}
\label{app:scaling}

\begin{figure}[H]
\centering
\begin{subfigure}{.48\textwidth}
\includegraphics[width=\linewidth]{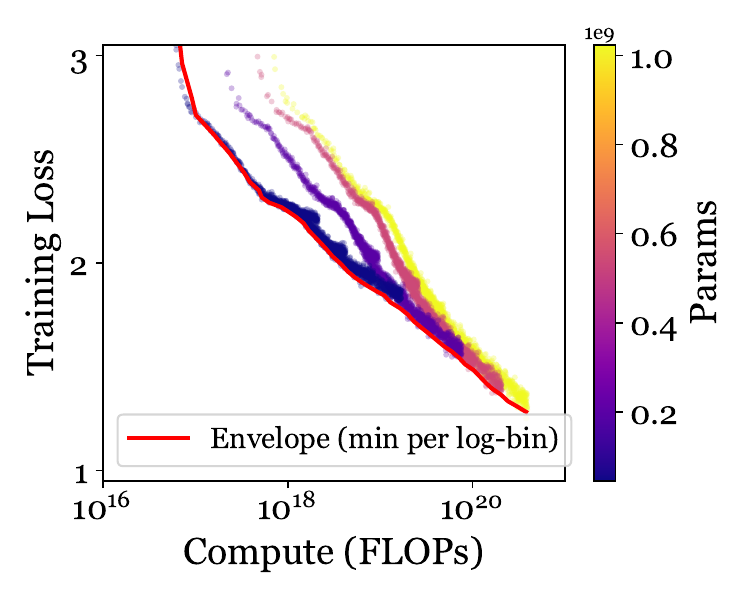}
\caption{Symmetric Dense}
\end{subfigure}\hfill
\begin{subfigure}{.48\textwidth}
\includegraphics[width=\linewidth]{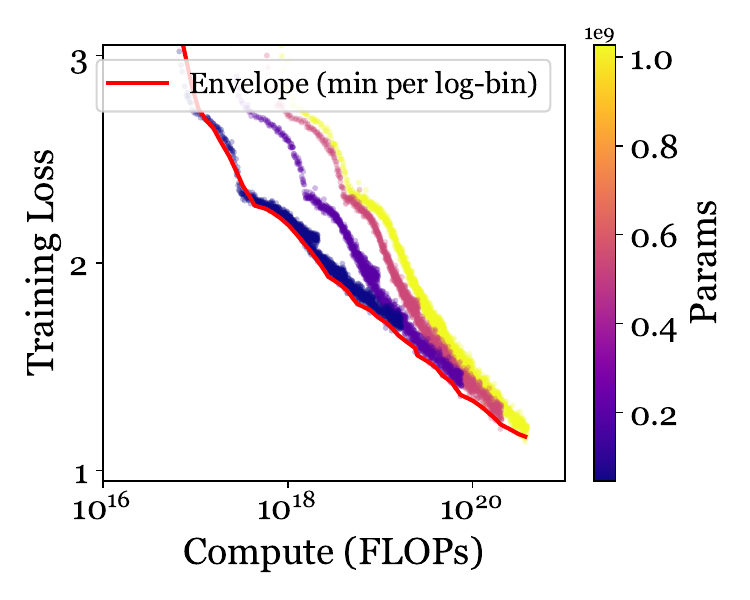}
\caption{Symmetric MoE}
\end{subfigure}
\begin{subfigure}{.48\textwidth}
\includegraphics[width=\linewidth]{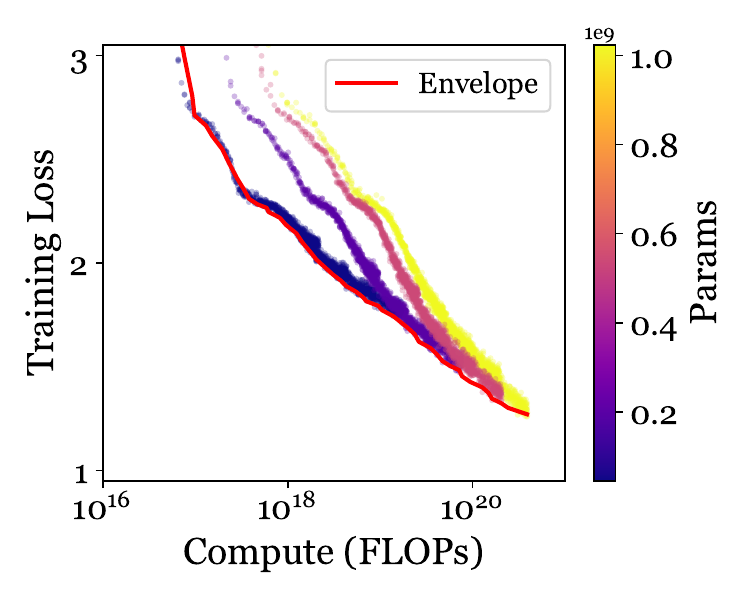}
\caption{5-of-6 Dense}
\end{subfigure}\hfill
\begin{subfigure}{.48\textwidth}
\includegraphics[width=\linewidth]{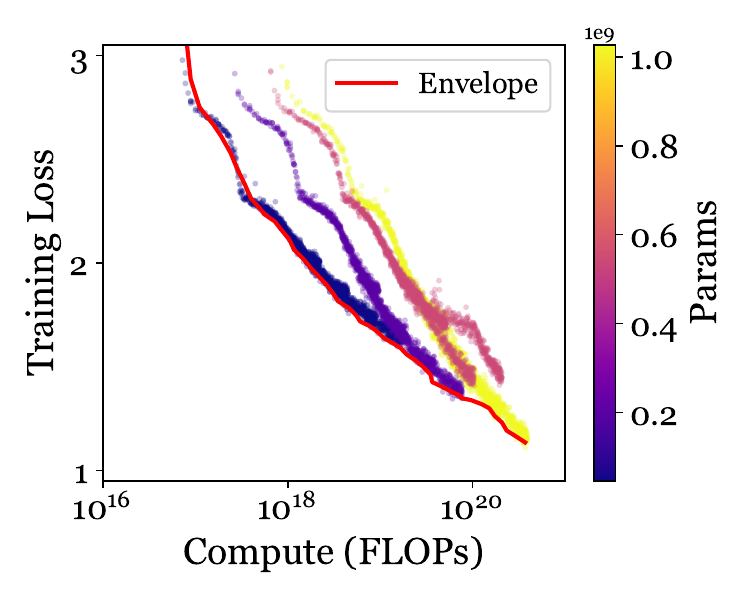}
\caption{5-of-6 MoE}
\end{subfigure}
\caption{Per-family pre-training loss traces and compute-frontier plots.}
\label{fig:family-scaling}
\end{figure}

Equation~\ref{eq:scaling} uses parameter and token counts in their original units and is fitted to training loss with BFGS under a Huber objective ($\delta=0.1$, weight decay $5\times 10^{-4}$). Table~\ref{tab:fit} gives point-estimate coefficients for each family without bootstrap uncertainty intervals; because each family uses its own asymptote $c$ ($0.534$ Dense vs.\ $0.445$ MoE, difference $0.089$ nat), the asymptote shift absorbs most of the fitted loss gap, and the coefficients should be read as an empirical summary over the 8B--64B fitting grid (128B extends downstream evaluation). Figure~\ref{fig:family-scaling} displays the family-specific training traces and compute frontiers.

\paragraph{Analytic per-sequence FLOP accounting across allocations.}
Table~\ref{tab:fit} and Figure~\ref{fig:allocation-scaling} index compute by the standard active-parameter proxy $C=6ND$. Under span corruption, however, the encoder processes most of each 1,024-token packed row ($L_{\mathrm{enc}}=(1-m+m/s)L$) while the decoder processes only the corrupted spans and sentinel tokens ($L_{\mathrm{dec}}=(m+m/s)L$). Counting exact linear projections and attention operations across the Table~\ref{tab:architecture} shapes at $L=1{,}024$, moving from symmetric to 5-of-6 raises per-sequence training FLOPs by $1.27$--$1.31\times$ under standard 15\% span-3 corruption ($L_{\mathrm{enc}}=0.90L$, $L_{\mathrm{dec}}=0.20L$) and by $1.18$--$1.21\times$ at the 22.25\% masked-token fraction observed in validation packs ($L_{\mathrm{enc}}=0.85L$, $L_{\mathrm{dec}}=0.30L$). Consequently, the 8$\times$ token reduction at the 8B-versus-64B MoE endpoints for 100M--500M still corresponds to roughly $6.2$--$6.8\times$ fewer net training FLOPs (and $6.1\times$ at 1B under 15\% span-3).

\subsection{Allocation-dependent pre-training curves}
\label{app:allocation-scaling}

\begin{figure}[H]
\centering
\includegraphics[width=.48\textwidth]{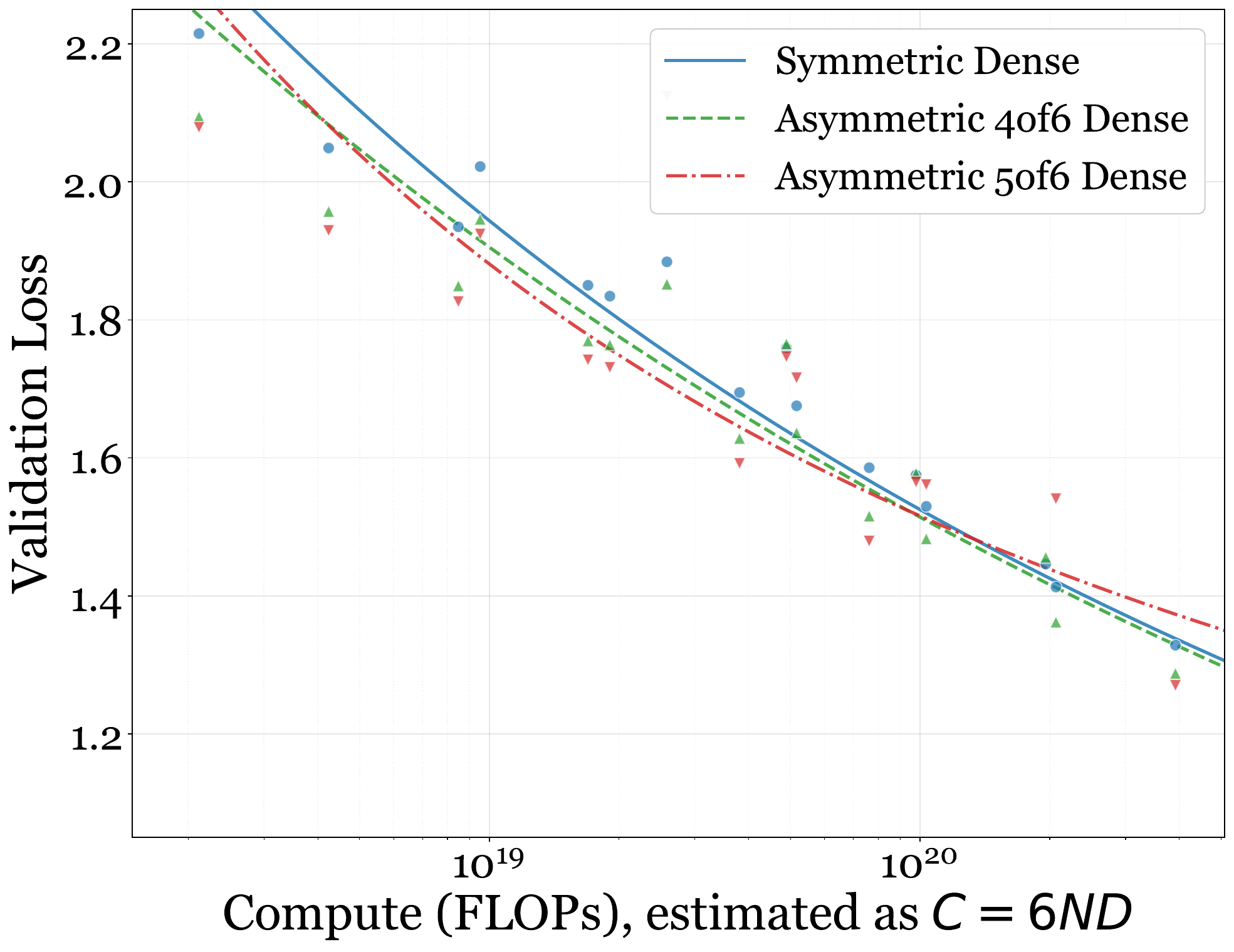}
\includegraphics[width=.48\textwidth]{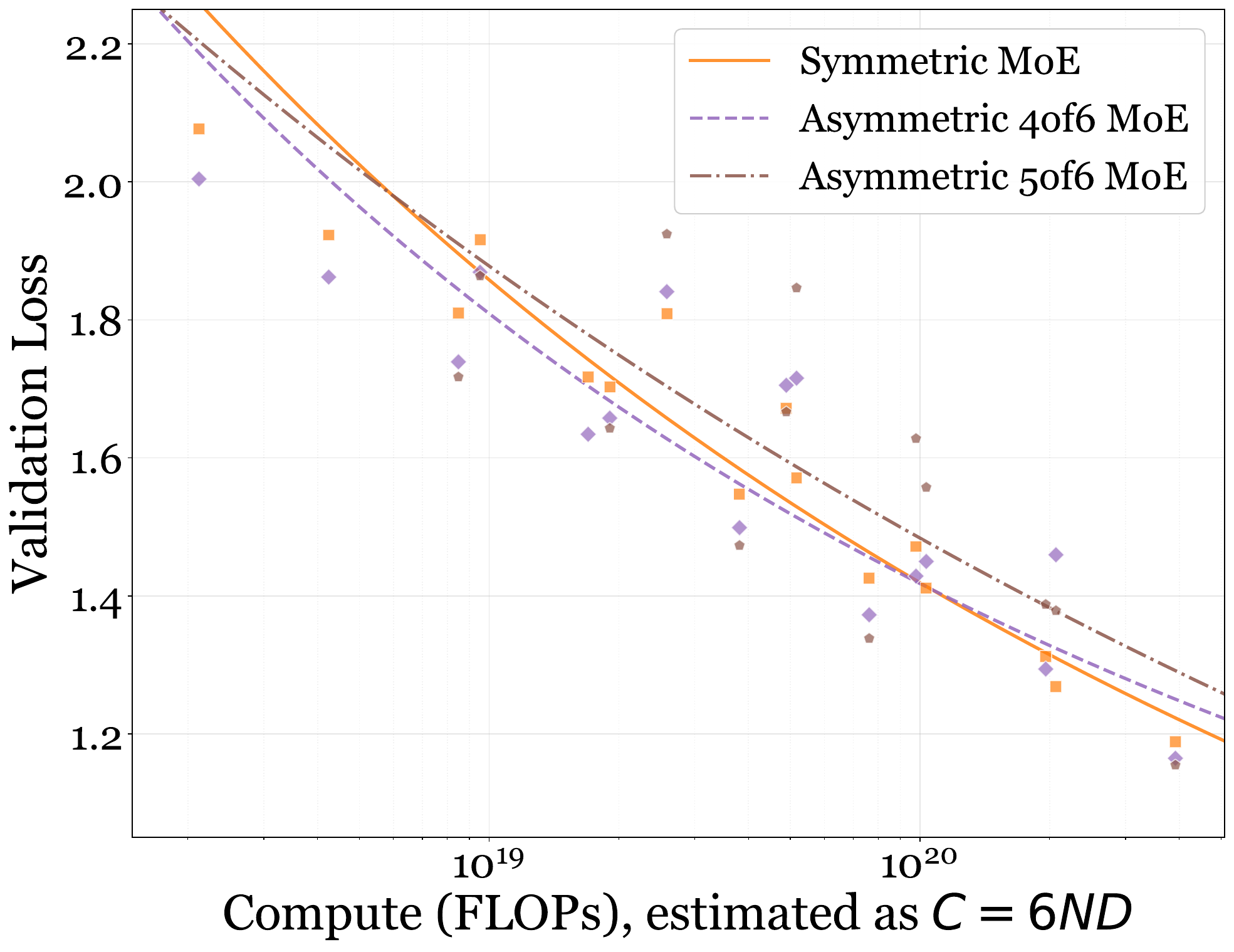}
\caption{Pre-training scaling for symmetric, 4-of-6, and 5-of-6 allocations. Dense (left) and MoE (right) are shown separately. Lines show log-log power-law fits of validation loss against the nominal/symmetric compute proxy ($C=6ND$) over the measured range (distinct from the Table~\ref{tab:fit} training-loss fits).}
\label{fig:allocation-scaling}
\end{figure}

\begin{figure}[H]
\centering
\includegraphics[width=.92\textwidth]{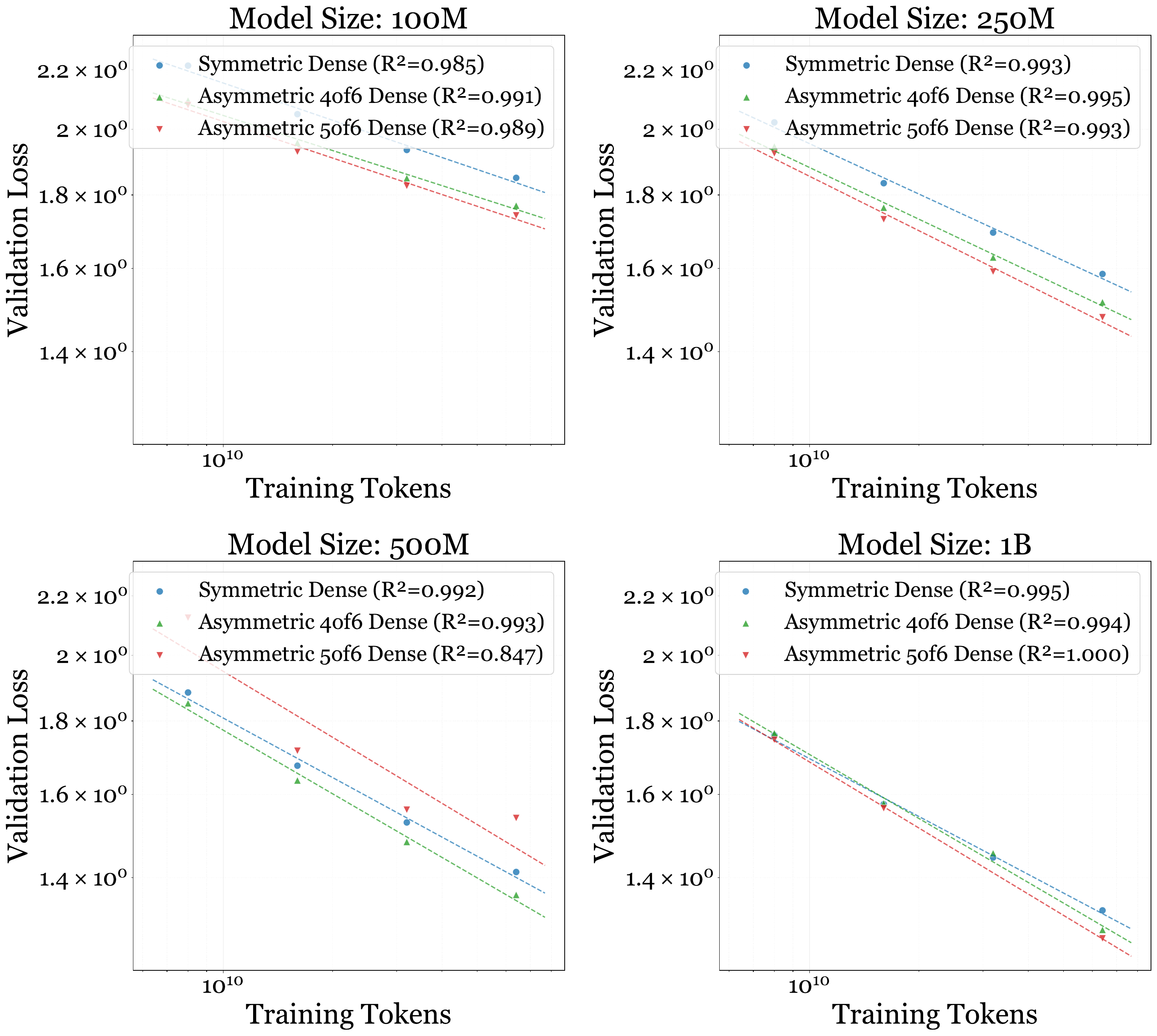}
\caption{Dense pre-training loss versus training tokens, grouped by nominal model scale: 100M, 250M, 500M, and 1B. Each panel compares all three encoder/decoder allocations at fixed scale.}
\label{fig:allocation-by-size}
\end{figure}

The allocation comparisons provide complementary views of the pre-training response. Figure~\ref{fig:allocation-scaling} overlays symmetric, 4-of-6, and 5-of-6 allocations separately for Dense and MoE, and Figure~\ref{fig:allocation-by-size} resolves the Dense trajectories by nominal model size. Their relative positions vary with compute and scale. In particular, the 500M panel separates the Dense allocations more strongly than the other sizes. The downstream allocation results in Section~\ref{sec:allocation} measure transfer directly across this range of pre-training behavior.

\section{Evaluation Protocols and Task Metrics}
\label{app:evaluation}

The 21-task supervised suite consists of 16 sequence-level or affinity tasks, two residue-level secondary-structure tasks, and three PPI tasks. Contact prediction extends the external models' LoRA evaluation to 22 tasks. Sequence-level and PPI probing form a 19-task matrix, with residue-level SSP measured through its own prediction head.

\begin{table}[H]
\caption{Metrics for sequence-level and PPI probing. SSP-Q3/Q8 use residue accuracy. Golden-PPI uses AUROC for probing and PR-AUC for LoRA; adaptation gains compare identical metrics.}
\label{tab:metrics}
\centering\small
\begin{tabular}{@{}ll@{}}
\toprule
Tasks & Reported metric \\
\midrule
Enzyme catalytic activity, optimal temperature & Pearson correlation \\
GB1 fitness, fluorescence, stability, optimal pH & Spearman correlation \\
Fold, antibiotic resistance, localization & Multiclass accuracy \\
Metal-ion binding, solubility, human-PPI, yeast-PPI & Accuracy \\
Cloning, material production, peptide-HLA, TCR-pMHC & AUROC \\
Thermostability & MCC \\
Golden-PPI (frozen probing) & AUROC \\
\bottomrule
\end{tabular}
\end{table}

\paragraph{Frozen representations.}
Sequence representations are mean-pooled from final-layer encoder states; multi-sequence tasks concatenate one representation per input sequence. Supervised heads are fitted with AdamW (learning rate selected on validation data from $\{10^{-3},10^{-4}\}$, batch size 1,024) on the task training split, with validation-based selection. Study models use four probe seeds ($\{865, 138, 979, 244\}$) and up to 2,000 probe epochs (500 for PPI); external models use 20 probe seeds. BioMAP sequence tasks use a two-layer ReLU MLP of hidden width 128, PPI tasks use hidden width 640, and fold classification uses a linear frozen head. External models use task-specific heads, including an MLP fold head. Within-grid architectural comparisons keep the head procedure fixed. Reported probing scores are means over probe seeds, describing downstream-head variation for each pre-trained representation.

\paragraph{Data splits.}
Evaluation follows the BioMAP benchmark training, validation, and test splits~\citep{chen2024xtrimopglm} and public PPI splits. For tasks without a predefined validation split, 10\% of the training set is held out randomly for selection. Pair-input tasks involve two sequences for PPI and peptide-HLA and three for TCR-pMHC. Validation scores determine hyperparameters and training epochs; the selected configuration supplies its test score. ProteinGym evaluates conditional sequence scores directly, without an assay-specific supervised head.

\paragraph{LoRA.}
LoRA adapts only the encoder (the decoder and language-modeling head are discarded). Adapters target \texttt{q\_proj}, \texttt{k\_proj}, \texttt{v\_proj}, \texttt{o\_proj}, \texttt{gate\_proj}, \texttt{up\_proj}, and \texttt{down\_proj} across attention and both routed and shared expert FFNs, while the MoE router stays frozen. We set $\alpha=r$ with LoRA dropout $0.0$, AdamW with $(\beta_1,\beta_2)=(0.9,0.95)$, weight decay $0.1$, gradient clipping $1.0$, bfloat16 precision, 5\% linear warmup, and cosine decay to $10^{-6}$. The backbone adapter learning rate uses a $0.1\times$ multiplier relative to the head learning rate on the 17 paired tasks ($1.0\times$ on SSP). Training uses binary cross-entropy for binary classification, cross-entropy for multiclass tasks, and a Student-$t$ loss ($\nu=4$) for regression; under adaptation, fold classification uses the 128-wide MLP head alongside the other BioMAP tasks (640 for PPI). The nine-configuration search sweeps ranks $\{16,32,64\}$ and head learning rates $\{10^{-3},5\times10^{-4},10^{-4}\}$ at seed 42, selecting the epoch and rank/learning-rate combination by validation score before reporting the signed test score.

Most tasks run 20 epochs; task-specific schedules are metal-ion binding (15), solubility and peptide-HLA (5), and stability, optimal pH, TCR-pMHC, human-PPI, and golden-PPI (10), with task-specific global batch sizes in $\{16,32,64\}$. The 100M/250M/500M models use 128B pre-training budgets and the 1B models use 64B budgets, with pair construction as specified below.

\paragraph{Statistical units.}
For a fixed task, $d_z=\overline{\Delta}/s(\Delta)$ standardizes differences across the studied model pairs. The denominator measures variation across scales and budgets. For the interaction, the same definition applies to $I_{t,j}$ in Equation~\ref{eq:interaction}, and the aggregate gives each of the 19 tasks equal weight. The interval $\overline d\pm t_{.975,18}s(d)/\sqrt{19}$ describes variation across these benchmark tasks, which may share data or biological content. Routing tests use one observation per task, with 14 observations. Profile-level correlations share a single task-effect vector. LoRA measures adaptation at one seed; repeated adaptation runs would provide a separate estimate of seed variation.

\section{Model Pairing and Evaluation Coverage}
\label{app:coverage}

The primary comparisons pair models at the same task, nominal scale and training budget, using snapshots at or beyond 95\% of the scheduled updates. Snapshots below this threshold (10 of 120 runs, all Dense, stopped at 12.5--50\% completion; Table~\ref{tab:budget}) are omitted from the ProteinGym grids and from all primary comparisons. The full-grid sensitivity analyses include them, and a dagger marks any comparison that uses one. The same rule applies to ProteinGym, supervised architectural comparisons, four-model interactions, LoRA pairs and the performance reference used for routing.

\begin{table}[H]
\caption{Snapshots below 95\% of their scheduled updates (10 of 120 configurations, all Dense), with exact percentage of scheduled updates completed. They are omitted from primary comparisons and enter only the full-grid sensitivity analyses, where daggers mark the comparisons that use them.}
\label{tab:budget}
\centering\small
\input{generated/budget_exclusions.tex}
\end{table}

The frozen-probing matrix contains 2,276 of 2,280 possible scores across 120 model configurations and 19 tasks. Each task comparison uses the intersection of model observations for its contrast. Task-specific pair counts accompany the effects in the result tables (with 15--16 matched quadruplets per task for 4-of-6 and 12--14 for 5-of-6 in Table~\ref{tab:interaction-tasks}), and the machine-readable data provide the underlying scores.

LoRA evaluation comprises 243 completed nine-configuration sweeps across 24 checkpoints and 19 tasks, including 31 residue-level SSP sweeps (21 SSP-Q3, 10 SSP-Q8) and 212 sweeps on the 17 sequence- and pair-level tasks paired with frozen probing on identical metrics (203 pairs under the 95\% completion rule, of which 190 improve: 94\% under both rules). On the six tasks in Figure~\ref{fig:lora}, LoRA improves in 98\% of comparisons under both rules. Thus the adaptation result is consistent across the two comparison sets.

\section{ProteinGym Fitness Scoring}
\label{app:pg}

We evaluate the ProteinGym v1.3 substitution benchmark (217 DMS assays). For each substitution from residue $w_i$ to $m_i$ at position $i$, the encoder receives the wild-type sequence with position $i$ replaced by a sentinel token, and the decoder receives the prefix \texttt{[CLS, TASK, SENTINEL]} and outputs log-probabilities over standard amino acids at index 2, giving $s_i=\log p(m_i\mid x_{-i})-\log p(w_i\mid x_{-i})$. Multi-substitution variants sum independently masked single-position scores $\sum_{i\in M} s_i$. For wild-type sequences exceeding the 1,024-token encoder limit, each mutated site is scored within a centered 1,024-token window following ProteinGym's optimal-window protocol.

The primary aggregate is the arithmetic mean of the \emph{signed} assay-level Spearman correlations over the same 217 substitution DMS assays for each model. Every assay receives equal weight; Table~\ref{tab:pg-sensitivity} also reports mean absolute correlation, and category-balanced averaging gives the same direction ($+0.072$ for Dense and $+0.092$ for MoE at 5-of-6, positive in every 8B--64B pair). Validation against reference ESM-2 scores agrees within 0.01 on 215 of 217 assays at 8M (the remaining two differ only in long-sequence window boundaries) and on all ten tested assays each at 150M and 650M.

\begin{table}[H]
\caption{Dense ProteinGym grid: mean signed assay-level Spearman over the 217 assays.}
\label{tab:pg-dense}
\centering\small
\input{generated/pg_dense_grid.tex}
\end{table}

\begin{table}[H]
\caption{MoE ProteinGym grid: mean signed Spearman over the same 217 assays and the same model-size/token-budget grid as the Dense family.}
\label{tab:pg-moe}
\centering\small
\input{generated/pg_moe_grid.tex}
\end{table}

\begin{table}[H]
\caption{Allocation effects under alternative comparison sets and score definitions over 8B--64B. Entries give mean change relative to symmetric allocation and positive/total pairs. The first two columns use signed Spearman; the last uses mean absolute assay correlation on the matched pairs.}
\label{tab:pg-sensitivity}
\centering\small
\input{generated/pg_sensitivity.tex}
\end{table}

The 5-of-6 advantage is positive on average under both score definitions. In the primary signed-correlation comparison, every Dense and MoE pair improves over 8B--64B (note that one early Dense cell, 100M 4-of-6 at 8B, is slightly negative at $-0.0046$, reflecting an uncalibrated short-budget checkpoint). Moving from 64B to 128B narrows the MoE 5-of-6 gain at all four scales ($+0.1075$ to $+0.0397$ at 100M, $+0.1548$ to $+0.1189$ at 250M, $+0.1213$ to $+0.0865$ at 500M, and $+0.0358$ to $-0.0092$ at 1B), and at 128B the largest grid score is 0.3552 for symmetric 1B MoE (against 0.3460 for 5-of-6). The paired allocation estimates summarize the 8B--64B range, while the complete grid shows how the architecture ordering evolves at individual scales and longer training budgets.

\section{Per-Task Sparsity and Interaction Results}
\label{app:interaction}

Table~\ref{tab:moe-tasks} reports native-unit effects separately for every task. Biological groups organize the presentation, with inference and aggregation performed at task level. Fold and GB1 fitness each contribute one sequence-level task. Table~\ref{tab:interaction-tasks} combines Dense/MoE and symmetric/asymmetric models in the four-way comparison defined in Equation~\ref{eq:interaction}.

\begin{table}[H]
\caption{MoE minus Dense over 8B--128B under the pairing protocol in Section~\ref{sec:design}. Each entry gives the mean change and positive/total pair count. Changes retain the native metric of each row.}
\label{tab:moe-tasks}
\centering\small
\input{generated/moe_per_task.tex}
\end{table}

\begin{table}[H]
\caption{Layer-allocation by sparsity interaction for each task. Native-unit change and standardized paired effect $d_z$ follow Equation~\ref{eq:interaction}, using all four component models at the same scale and training budget.}
\label{tab:interaction-tasks}
\centering\small
\input{generated/interaction_per_task.tex}
\end{table}

\begin{table}[H]
\caption{Task-level summary of the interaction. Each task contributes one standardized mean effect; intervals describe variation over these 19 benchmark tasks.}
\label{tab:interaction-summary}
\centering\small
\input{generated/interaction_summary.tex}
\end{table}

The standardized task-level tests give $p=0.0010$ for 4-of-6 and $p=0.0124$ for 5-of-6; these are exploratory tests for the two allocation contrasts. Because tasks share the same trained checkpoints, we also cluster by matched scale--budget quadruplets ($n=16$ quadruplets for 4-of-6, $n=14$ for 5-of-6), averaging task-standardized interactions across the 19 tasks within each quadruplet: 4-of-6 is positive in 14/16 quadruplets ($t=2.24$, $p=0.041$; raw-unit quadruplet mean $+0.0092$, $p=0.017$) and 5-of-6 is positive in 10/14 quadruplets ($t=1.73$, $p=0.107$; raw-unit quadruplet mean $+0.0095$, $p=0.031$). For reference on the allocation main effect under frozen probing alone (8B--128B), 5-of-6 exceeds symmetric on 6/19 tasks (112/264 pairs) for Dense and 8/19 tasks (189/379 pairs) for MoE. Note also that $d_z=\overline{\Delta}/s(\Delta)$ in Figure~\ref{fig:interaction} scales each task by its within-allocation pair dispersion $s(\Delta)$; on fluorescence, for example, the raw MoE--Dense gap shrinks from $-0.0238$ (symmetric) to $-0.0173$ (4-of-6) and $-0.0141$ (5-of-6), while $s(\Delta)$ drops from $0.0256$ to $0.0121$ and $0.0149$, producing $d_z=-0.93$, $-1.43$ and $-0.95$.

\section{Adaptation Results}
\label{app:lora}

Table~\ref{tab:lora-tasks} summarizes every task with paired LoRA and frozen-probing measurements under the comparison protocol. The six tasks in Figure~\ref{fig:lora} have the largest number of model comparisons. Tables~\ref{tab:lora-matrix-1} and~\ref{tab:lora-matrix-2} give their complete model-level results, including the full-grid observations marked by daggers. Across those six densely evaluated tasks (35 matched pairs), 5-of-6 minus symmetric LoRA scores average $+0.0004$, with task means within $\pm 0.008$ on every task (from $-0.0073$ on solubility to $+0.0055$ on fold; individual pairs span $-0.0188$ to $+0.0218$). Pooling allocations over the matched LoRA checkpoints demonstrates bidirectional compression of MoE--Dense differences: frozen MoE deficits close on GB1 fitness ($-0.0244$ to $-0.0025$, $n=10$), fluorescence ($-0.0102$ to $-0.0024$, $n=10$) and stability ($-0.0031$ to $+0.0293$, $n=3$), while frozen MoE advantages likewise shrink on fold ($+0.0548$ to $+0.0188$, $n=9$, where adaptation also replaces the linear frozen head with the 128-wide MLP), solubility ($+0.0153$ to $+0.0042$, $n=9$), metal-ion binding ($+0.0068$ to $+0.0048$, $n=9$), peptide-HLA ($+0.0053$ to $-0.0001$, $n=8$), localization ($+0.0299$ to $+0.0244$, $n=4$) and optimal temperature ($+0.0358$ to $-0.0175$, $n=4$). The accompanying CSV supplies each pair's selected rank, learning rate, epoch, probing score and LoRA score.

\begin{table}[H]
\caption{Six-task adaptation matrix, part 1. Entries give LoRA test scores and changes from the same model's frozen probe. GB1 fitness and fluorescence use Spearman; solubility uses accuracy. Models up to 500M use 128B budgets; 1B models use 64B. Daggers follow Appendix~\ref{app:coverage}.}
\label{tab:lora-matrix-1}
\centering\small
\input{generated/lora_matrix_1.tex}
\end{table}

\begin{table}[H]
\caption{Six-task adaptation matrix, part 2. Fold and metal-ion use accuracy; peptide-HLA uses AUROC. The budget and completion conventions match Table~\ref{tab:lora-matrix-1}.}
\label{tab:lora-matrix-2}
\centering\small
\input{generated/lora_matrix_2.tex}
\end{table}

\section{External Model Comparisons}
\label{app:baselines}

The external evaluation spans ESM-2 at 8M, 35M, 150M, 650M, 3B and 15B; ProstT5 as an encoder-decoder model; and ESMC-6B and ESM3-1B for both frozen probing and adaptation. Tables~\ref{tab:baseline-esm2} and~\ref{tab:baseline-other} report the 18 BioMAP tasks and three PPI tasks, using the task metrics and head procedures in Appendix~\ref{app:evaluation}. Table~\ref{tab:baseline-lora} gives the external models' adapted performance.

\begin{table}[H]
\caption{ESM-2 frozen-probing results over 18 BioMAP tasks and three PPI tasks. Column headings give model size. Entries are mean scores under the task metrics shown in each row. Golden-PPI probing uses AUROC.}
\label{tab:baseline-esm2}
\centering\scriptsize
\input{generated/baseline_esm2.tex}
\end{table}

\begin{table}[H]
\caption{Encoder-decoder and newer model references across 21 tasks. The study column is 1B symmetric MoE trained on 128B tokens (far fewer tokens than large public PLMs, and using a linear frozen fold head versus the external models' MLP fold head; Appendix~\ref{app:evaluation}). PPI entries report frozen probing: AUROC for Golden-PPI and accuracy for Human-PPI and Yeast-PPI.}
\label{tab:baseline-other}
\centering\small
\input{generated/baseline_other.tex}
\end{table}

\begin{table}[H]
\caption{LoRA results for ESMC-6B and ESM3-1B on 22 tasks. Entries are validation-selected test scores at one seed. Golden-PPI uses PR-AUC for adaptation; contact prediction uses top-$L/5$ accuracy with a task-specific head.}
\label{tab:baseline-lora}
\centering\small
\input{generated/baseline_lora.tex}
\end{table}

The external tables report scores under each model's evaluation configuration. Probing means summarize variation across downstream-head seeds, while LoRA reports validation-selected adaptation at one seed. Each table specifies the task metric, including cases where probing and adaptation evaluate different metrics.

\section{Downstream Performance across Training Compute}
\label{app:downstream-compute}

\begin{figure}[H]
\centering
\includegraphics[width=\textwidth]{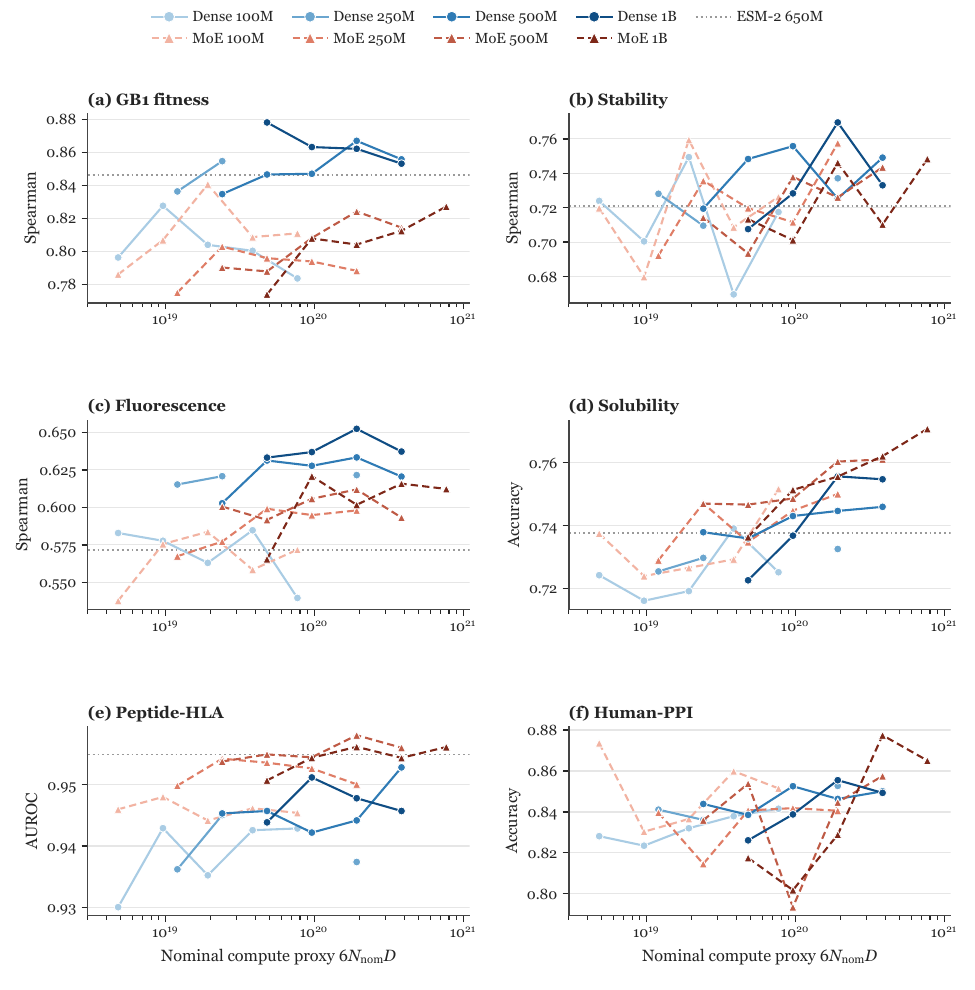}
\caption{Downstream performance versus nominal pre-training compute for three regression and three binary-classification tasks. Blue solid lines are Dense and red dashed lines MoE models; darker shades mark larger nominal scales. Each curve follows training budgets at fixed scale. Metrics are named separately on each vertical axis. Dotted horizontal lines show ESM-2-650M scores.}
\label{fig:downstream-compute-1}
\end{figure}

\begin{figure}[H]
\centering
\includegraphics[width=\textwidth]{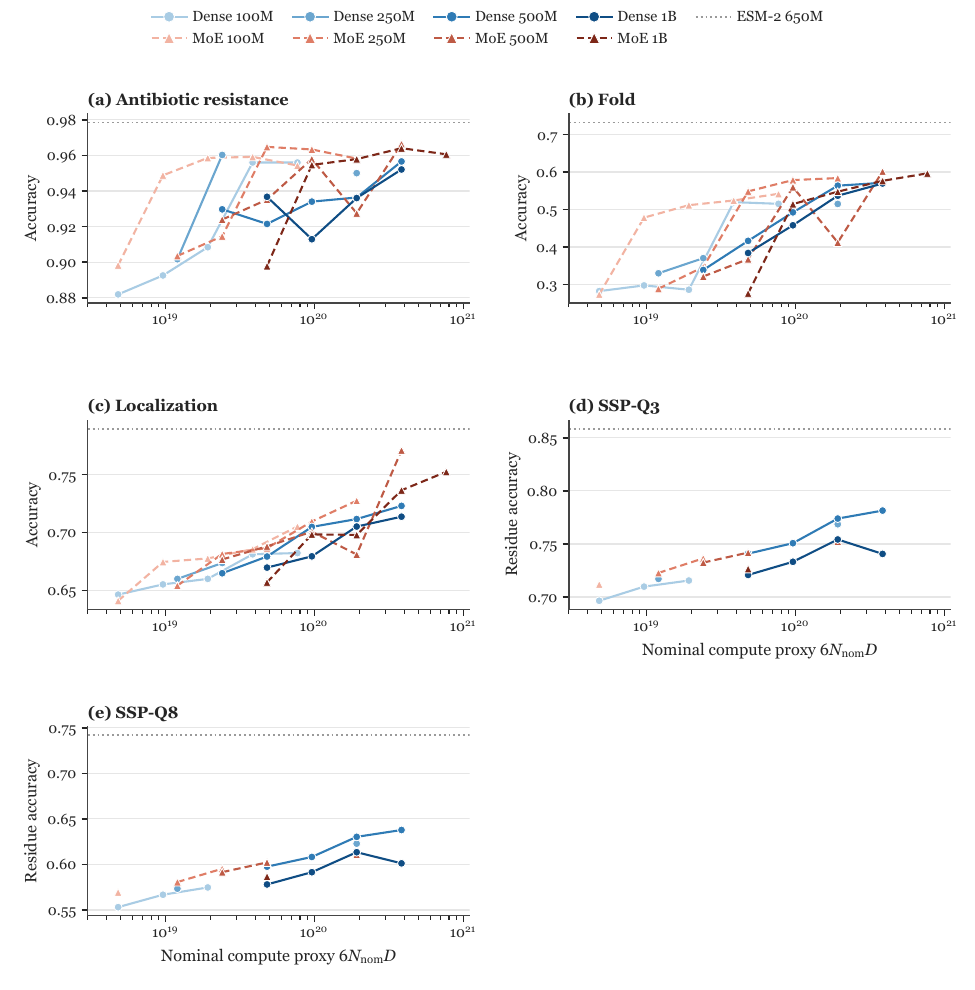}
\caption{Downstream performance versus nominal pre-training compute for three multiclass tasks and SSP-Q3/Q8. Plot conventions match Figure~\ref{fig:downstream-compute-1}. The SSP panels use validation-selected test accuracy from the 50-epoch per-residue probing protocol described above.}
\label{fig:downstream-compute-2}
\end{figure}

Figures~\ref{fig:downstream-compute-1} and~\ref{fig:downstream-compute-2} resolve the symmetric Dense and MoE results by model scale and training budget. Each line connects token budgets at a fixed nominal scale, so changes along a line measure additional pre-training within that model family. The task-specific trajectories complement the paired architectural effects in Section~\ref{sec:interaction}.

The horizontal axis is the nominal compute proxy $C_{\mathrm{nom}}=6N_{\mathrm{nom}}D$, where $N_{\mathrm{nom}}\in\{100\mathrm{M},250\mathrm{M},500\mathrm{M},1\mathrm{B}\}$ indexes model scale and $D$ is the training-token budget. This proxy provides a common axis for the architecture grid; it does not measure attention, routing, or communication costs. The comparisons follow the training-budget rule in Appendix~\ref{app:coverage}. Sequence-level scores use the four-seed probing means. SSP curves use dedicated 50-epoch per-residue probes at seed 138, with validation accuracy selecting the test score. The ESM-2-650M horizontal lines show external score references under the protocol in Appendix~\ref{app:evaluation}; their positions do not specify pre-training compute.

\section{Routing Analysis and Sensitivity}
\label{app:routing}

For two expert-selection distributions $P$ and $Q$, let $M=(P+Q)/2$. We compute
\begin{equation}
\operatorname{JS}(P,Q)=\tfrac12\operatorname{KL}_2(P\Vert M)+\tfrac12\operatorname{KL}_2(Q\Vert M),
\end{equation}
with base-two logarithms. Shannon entropy likewise uses base two, so uniform use of 16 routed experts gives 4 bits. For each checkpoint, router hooks collect top-3 routed-expert indices across all returned tokens on up to 1,000 downstream test sequences per task and on a pre-training reference of 2,000 packed UniRef100 rows sampled from pre-training shards (excluding the always-active shared expert). For the 53-profile sweep (20 4-of-6, 20 5-of-6, and 13 symmetric MoE checkpoints), counts were summed across encoder layers before normalization into pooled distributions $P$ and $Q$. Because expert indices are not aligned across layers (making pooled JS sensitive to layerwise expert permutations), we also validate the task-level pattern using permutation-invariant layer-averaged divergence $\overline{\operatorname{JS}}=\frac{1}{L}\sum_{\ell=1}^{L}\operatorname{JS}(P_\ell,Q_\ell)$ on the seven symmetric MoE checkpoints with archived per-layer counts (100M--1B at 64B, plus 1B at 8B, 16B and 32B) and on the three 1B-64B allocations (symmetric, 4-of-6 and 5-of-6).

\begin{table}[H]
\caption{Task-level routing association. Performance effects compare symmetric MoE and Dense over matched 8B--64B pairs. Mean JS averages 53 pooled encoder routing profiles. $d_z$ standardizes each task's performance difference before relating it to routing shift.}
\label{tab:routing-tasks}
\centering\small
\input{generated/routing_per_task.tex}
\end{table}

\begin{table}[H]
\caption{Routing sensitivity to task metrics and comparison set. Alternative metrics use Spearman for optimal temperature and AUROC for thermostability; primary metrics use Pearson and MCC. ``Profile mean'' averages 53 correlations with the common task-effect vector for that row.}
\label{tab:routing-sensitivity}
\centering\small
\input{generated/routing_sensitivity.tex}
\end{table}

The primary 53-profile estimate uses matched 8B--64B budgets and the task metrics in Table~\ref{tab:metrics} (asymptotic Spearman $p=0.0165$; exact two-sided permutation $p=0.0191$ over the 14 single-sequence tasks). The permutation-invariant layer-averaged check reproduces the same direction and task ordering: across the seven archived per-layer symmetric MoE checkpoints, layer-averaged JS correlates strongly with the 53-profile pooled score ($r=0.824$, $p=2.9\times 10^{-4}$; $\rho=0.666$, $p=0.0093$) and negatively with the symmetric MoE--Dense task effect ($r=-0.744$, $p=0.0023$; $\rho=-0.596$, $p=0.0246$); at 1B-64B, layer-averaged JS gives $r=-0.856$, $\rho=-0.626$ ($p=0.017$) for symmetric, $r=-0.833$, $\rho=-0.534$ ($p=0.049$) for 4-of-6, and $r=-0.895$, $\rho=-0.706$ ($p=0.005$) for 5-of-6. Crucially, under both pooled and layer-averaged JS, removing the three high-shift mutational-landscape tasks (GB1 fitness, fluorescence and stability) eliminates any correlation across the remaining 11 broader proteome tasks (Table~\ref{tab:routing-sensitivity}: pooled $r=-0.015$, $\rho=-0.227$, $p=0.50$; layer-averaged $r=-0.159$, $\rho=-0.191$, $p=0.57$). For each row of Table~\ref{tab:routing-sensitivity}, a single task-level performance vector is constructed from symmetric model pairs and used in all 53 profile correlations (which are therefore not 53 independent tests); recomputing with each allocation's own MoE--Dense effect vector gives the same negative direction across all three allocations. Routing interventions with a fixed model and downstream learning procedure would test the causal contribution of this exploratory association.

\section{Scope and Extensions}
\label{app:scope}

\paragraph{Training budgets and fitting range.}
The scaling fit characterizes models from 100M to 1B nominal active parameters over 8B--64B tokens, with transfer evaluation extending to 128B. Wider ranges would test the persistence of these trends. Each family follows the architecture grid in Table~\ref{tab:architecture}; pre-training loss and downstream scores describe its response to scale and data under the corresponding training configuration.

\paragraph{Encoder capacity and shape.}
Holding encoder depth fixed while varying decoder depth would isolate another aspect of capacity allocation. An orthogonal sweep over width, depth and attention heads would complement the allocation study with the shape question investigated for text Transformers by \citet{tay2021scale}.

\paragraph{Adaptation.}
The LoRA comparison measures the gain of validation-selected adaptation over frozen probing of the same model. Repeating the search across adaptation seeds would quantify seed variation and support comparisons of architectural rankings after tuning. External-model evaluation adds comparisons across pre-training datasets and objectives, with each model's task heads specified in Appendix~\ref{app:evaluation}.

\paragraph{Biological evaluation.}
Conditional mutation scoring evaluates how models rank experimentally measured sequence variants. Scaffold-conditioned design, infilling quality and experimental validation address complementary aspects of protein generation. Evaluations that explicitly control pre-training overlap and protein-family relationships would further characterize generalization beyond the benchmark splits, including for PPI tasks.

\paragraph{Routing interventions.}
Routing shift provides a diagnostic association. Experiments that change routing without changing the downstream data, head, or checkpoint would be needed to determine how much of the transfer difference routing causes. The present study identifies where such interventions are likely to be informative.

%% file: generated/budget_exclusions.tex
\begin{tabular}{@{}lrr@{}}
\toprule
Checkpoint & Nominal tokens & Completed \\
\midrule
100M 5-of-6 Dense & 64B & 25.0\% \\
1B 4-of-6 Dense & 64B & 12.5\% \\
1B 5-of-6 Dense & 32B & 25.0\% \\
1B 5-of-6 Dense & 64B & 50.0\% \\
1B Symmetric Dense & 128B & 12.5\% \\
250M 4-of-6 Dense & 32B & 25.0\% \\
250M 5-of-6 Dense & 32B & 50.0\% \\
250M 5-of-6 Dense & 64B & 12.5\% \\
250M Symmetric Dense & 32B & 50.0\% \\
250M Symmetric Dense & 64B & 25.0\% \\
\bottomrule
\end{tabular}

%% file: generated/pg_dense_grid.tex
\begin{tabular}{@{}llrrrrr@{}}
\toprule
Allocation & Size & 8B & 16B & 32B & 64B & 128B \\
\midrule
Symmetric & 100M & 0.0532 & 0.0638 & 0.0768 & 0.1076 & 0.1141 \\
Symmetric & 250M & 0.0826 & 0.1030 & -- & -- & 0.1673 \\
Symmetric & 500M & 0.0817 & 0.0919 & 0.1599 & 0.1968 & 0.2242 \\
Symmetric & 1B & 0.0828 & 0.1394 & 0.2012 & 0.2650 & -- \\
4-of-6 & 100M & -0.0046 & 0.1253 & 0.1190 & 0.1285 & 0.1501 \\
4-of-6 & 250M & 0.0923 & 0.1046 & -- & 0.1691 & 0.1855 \\
4-of-6 & 500M & 0.0864 & 0.1440 & 0.1534 & 0.1876 & 0.2219 \\
4-of-6 & 1B & 0.1110 & 0.1657 & 0.2120 & -- & 0.3346 \\
5-of-6 & 100M & 0.0542 & 0.1310 & 0.1721 & -- & 0.2109 \\
5-of-6 & 250M & 0.1317 & 0.1903 & -- & -- & 0.2707 \\
5-of-6 & 500M & 0.1675 & 0.1886 & 0.2368 & 0.2640 & 0.2783 \\
5-of-6 & 1B & 0.1031 & 0.2377 & -- & -- & 0.3396 \\
\bottomrule
\end{tabular}

%% file: generated/pg_moe_grid.tex
\begin{tabular}{@{}llrrrrr@{}}
\toprule
Allocation & Size & 8B & 16B & 32B & 64B & 128B \\
\midrule
Symmetric & 100M & 0.0919 & 0.1061 & 0.1067 & 0.1330 & 0.2175 \\
Symmetric & 250M & 0.1173 & 0.1293 & 0.1327 & 0.1542 & 0.1932 \\
Symmetric & 500M & 0.1510 & 0.1780 & 0.1569 & 0.2017 & 0.2467 \\
Symmetric & 1B & 0.1664 & 0.2161 & 0.2537 & 0.2995 & 0.3552 \\
4-of-6 & 100M & 0.1282 & 0.1446 & 0.1669 & 0.1613 & 0.1937 \\
4-of-6 & 250M & 0.1451 & 0.1809 & 0.2101 & 0.2639 & 0.2628 \\
4-of-6 & 500M & 0.1250 & 0.1259 & 0.2692 & 0.2185 & 0.3011 \\
4-of-6 & 1B & 0.1842 & 0.2280 & 0.3154 & 0.3307 & 0.3503 \\
5-of-6 & 100M & 0.1436 & 0.2035 & 0.2331 & 0.2405 & 0.2573 \\
5-of-6 & 250M & 0.1790 & 0.2357 & 0.2689 & 0.3090 & 0.3122 \\
5-of-6 & 500M & 0.2032 & 0.2673 & 0.2971 & 0.3230 & 0.3332 \\
5-of-6 & 1B & 0.2207 & 0.2761 & 0.3003 & 0.3353 & 0.3460 \\
\bottomrule
\end{tabular}

%% file: generated/pg_sensitivity.tex
\begin{tabular}{@{}lrrr@{}}
\toprule
Comparison & Full grid & Matched budgets & Absolute-value sensitivity \\
\midrule
4-of-6 Dense & +0.0068 (12/16) & +0.0142 (10/13) & +0.0108 (8/13) \\
4-of-6 MoE & +0.0377 (14/16) & +0.0377 (14/16) & +0.0341 (14/16) \\
5-of-6 Dense & +0.0655 (16/16) & +0.0677 (11/11) & +0.0599 (10/11) \\
5-of-6 MoE & +0.0901 (16/16) & +0.0901 (16/16) & +0.0856 (16/16) \\
\bottomrule
\end{tabular}

%% file: generated/moe_per_task.tex
\begin{tabular}{@{}llrrr@{}}
\toprule
Task & Metric & Symmetric & 4-of-6 & 5-of-6 \\
\midrule
Enzyme activity & Pearson $r$ & +0.0000 (8/17) & +0.0050 (12/18) & +0.0033 (9/15) \\
GB1 fitness & Spearman $\rho$ & -0.0370 (3/17) & -0.0244 (0/18) & -0.0175 (3/15) \\
Stability & Spearman $\rho$ & -0.0063 (7/17) & -0.0040 (8/18) & +0.0091 (12/15) \\
Material production & AUROC & +0.0023 (13/17) & +0.0039 (15/18) & +0.0033 (12/15) \\
Solubility & Acc. & +0.0103 (15/17) & +0.0053 (11/18) & +0.0079 (12/14) \\
Cloning & AUROC & +0.0038 (12/17) & +0.0042 (15/18) & +0.0030 (11/15) \\
Metal-ion binding & Acc. & +0.0026 (10/17) & +0.0071 (14/18) & +0.0109 (12/15) \\
Fold & Acc. & +0.0165 (10/17) & +0.0759 (17/18) & +0.0741 (15/15) \\
Fluorescence & Spearman $\rho$ & -0.0238 (2/17) & -0.0173 (2/18) & -0.0141 (2/15) \\
Optimal pH & Spearman $\rho$ & +0.0137 (11/17) & +0.0251 (17/18) & +0.0225 (12/15) \\
Optimal temperature & Pearson $r$ & +0.0135 (13/17) & +0.0289 (14/18) & +0.0296 (12/15) \\
Thermostability & MCC & +0.0079 (10/16) & +0.0107 (15/18) & +0.0123 (13/14) \\
Antibiotic resistance & Acc. & +0.0093 (12/17) & +0.0269 (14/18) & +0.0182 (14/15) \\
Localization & Acc. & +0.0082 (11/17) & +0.0147 (17/18) & +0.0193 (14/15) \\
Peptide-HLA & AUROC & +0.0086 (17/17) & +0.0106 (18/18) & +0.0085 (14/15) \\
TCR-pMHC & AUROC & -0.0007 (8/17) & -0.0001 (9/18) & -0.0016 (3/15) \\
Golden-PPI & AUROC & -0.0023 (8/17) & -0.0004 (8/18) & -0.0008 (6/15) \\
Human-PPI & Acc. & -0.0021 (8/17) & +0.0086 (12/18) & +0.0076 (10/15) \\
Yeast-PPI & Acc. & -0.0015 (8/17) & -0.0083 (4/17) & -0.0018 (8/15) \\
\bottomrule
\end{tabular}

%% file: generated/interaction_per_task.tex
\begin{tabular}{@{}lrrrr@{}}
\toprule
Task & 4-of-6 change & $d_z$ & 5-of-6 change & $d_z$ \\
\midrule
Enzyme activity & +0.0043 & +0.303 & +0.0024 & +0.188 \\
GB1 fitness & +0.0128 & +0.340 & +0.0189 & +0.425 \\
Stability & +0.0056 & +0.101 & +0.0163 & +0.240 \\
Material production & +0.0017 & +0.260 & +0.0014 & +0.211 \\
Solubility & -0.0059 & -0.515 & -0.0051 & -0.605 \\
Cloning & +0.0008 & +0.082 & -0.0014 & -0.141 \\
Metal-ion binding & +0.0038 & +0.169 & +0.0091 & +0.406 \\
Fold & +0.0670 & +0.756 & +0.0603 & +0.625 \\
Fluorescence & +0.0063 & +0.200 & +0.0070 & +0.195 \\
Optimal pH & +0.0145 & +0.464 & +0.0123 & +0.355 \\
Optimal temperature & +0.0177 & +0.583 & +0.0174 & +0.323 \\
Thermostability & +0.0034 & +0.206 & +0.0066 & +0.361 \\
Antibiotic resistance & +0.0226 & +0.361 & +0.0109 & +0.340 \\
Localization & +0.0082 & +0.381 & +0.0107 & +0.451 \\
Peptide-HLA & +0.0019 & +0.319 & +0.0004 & +0.083 \\
TCR-pMHC & +0.0003 & +0.098 & -0.0010 & -0.378 \\
Golden-PPI & +0.0022 & +0.212 & +0.0016 & +0.138 \\
Human-PPI & +0.0125 & +0.566 & +0.0111 & +0.382 \\
Yeast-PPI & -0.0054 & -0.137 & +0.0006 & +0.017 \\
\bottomrule
\end{tabular}

%% file: generated/interaction_summary.tex
\begin{tabular}{@{}lrrr@{}}
\toprule
Allocation & Positive tasks & Mean standardized effect & 95\% interval \\
\midrule
4-of-6 & 17/19 & +0.250 & [0.117, 0.383] \\
5-of-6 & 16/19 & +0.190 & [0.046, 0.334] \\
\bottomrule
\end{tabular}

%% file: generated/lora_matrix_1.tex
\begin{tabular}{@{}lrrr@{}}
\toprule
Checkpoint & GB1 fitness & Fluorescence & Solubility \\
\midrule
100M Symmetric Dense & 0.9539 (+0.1702) & 0.6818 (+0.1422) & 0.7760 (+0.0509) \\
100M Symmetric MoE & 0.9521 (+0.1412) & 0.6824 (+0.1106) & 0.7806 (+0.0290) \\
100M 4-of-6 Dense & 0.9558 (+0.1615) & 0.6865 (+0.0893) & 0.7796 (+0.0576) \\
100M 4-of-6 MoE & 0.9536 (+0.1711) & 0.6866 (+0.1374) & 0.7838 (+0.0618) \\
100M 5-of-6 Dense & 0.9557 (+0.1724) & 0.6848 (+0.1351) & 0.7786 (+0.0704) \\
100M 5-of-6 MoE & 0.9529 (+0.1790) & 0.6804 (+0.1424) & 0.7756 (+0.0600) \\
250M Symmetric Dense & 0.9557 (+0.0936) & 0.6842 (+0.0627) & 0.7943 (+0.0618) \\
250M Symmetric MoE & 0.9542 (+0.1659) & 0.6859 (+0.0880) & 0.7950 (+0.0450) \\
250M 4-of-6 Dense & 0.9551 (+0.1414) & 0.6824 (+0.1003) & 0.7877 (+0.0700) \\
250M 4-of-6 MoE & 0.9524 (+0.1737) & 0.6775 (+0.0909) & 0.7839 (+0.0461) \\
250M 5-of-6 Dense & 0.9600 (+0.1581) & 0.6797 (+0.1167) & 0.7772 (+0.0658) \\
250M 5-of-6 MoE & 0.9547 (+0.1761) & 0.6779 (+0.1133) & 0.7884 (+0.0548) \\
500M Symmetric Dense & 0.9528 (+0.0970) & 0.6844 (+0.0640) & 0.7936 (+0.0476) \\
500M Symmetric MoE & 0.9471 (+0.1327) & 0.6819 (+0.0887) & 0.8009 (+0.0399) \\
500M 4-of-6 Dense & 0.9583 (+0.1335) & 0.6837 (+0.0765) & 0.7894 (+0.0546) \\
500M 4-of-6 MoE & 0.9582 (+0.1412) & 0.6810 (+0.0762) & 0.7982 (+0.0485) \\
500M 5-of-6 Dense & 0.9605 (+0.1442) & 0.6858 (+0.0872) & 0.7845 (+0.0601) \\
500M 5-of-6 MoE & 0.9594 (+0.1707) & 0.6810 (+0.0885) & 0.7921 (+0.0541) \\
1B Symmetric Dense & 0.9551 (+0.1020) & 0.6822 (+0.0450) & -- \\
1B Symmetric MoE & 0.9533 (+0.1409) & 0.6766 (+0.0608) & -- \\
1B 4-of-6 Dense$\dagger$ & 0.9560 (+0.1173) & 0.6814 (+0.0636) & 0.7747 (+0.0412) \\
1B 4-of-6 MoE & 0.9524 (+0.1202) & -- & 0.7957 (+0.0277) \\
1B 5-of-6 Dense$\dagger$ & 0.9541 (+0.1190) & 0.6843 (+0.0860) & -- \\
1B 5-of-6 MoE & -- & -- & -- \\
\bottomrule
\end{tabular}

%% file: generated/lora_matrix_2.tex
\begin{tabular}{@{}lrrr@{}}
\toprule
Checkpoint & Fold & Metal-ion binding & Peptide-HLA \\
\midrule
100M Symmetric Dense & 0.5234 (+0.0083) & 0.7545 (+0.0290) & 0.9650 (+0.0221) \\
100M Symmetric MoE & 0.5564 (+0.0146) & 0.7838 (+0.0372) & 0.9636 (+0.0183) \\
100M 4-of-6 Dense & 0.5422 (+0.0089) & 0.7860 (+0.0303) & 0.9659 (+0.0284) \\
100M 4-of-6 MoE & 0.5666 (-0.0041) & 0.7695 (+0.0126) & 0.9648 (+0.0223) \\
100M 5-of-6 Dense & 0.5247 (+0.0200) & 0.7763 (+0.0431) & 0.9633 (+0.0190) \\
100M 5-of-6 MoE & 0.5771 (+0.0189) & 0.7650 (-0.0038) & 0.9619 (+0.0174) \\
250M Symmetric Dense & 0.5900 (+0.0752) & 0.7808 (+0.0161) & 0.9599 (+0.0225) \\
250M Symmetric MoE & 0.5956 (+0.0117) & 0.7950 (+0.0387) & 0.9591 (+0.0090) \\
250M 4-of-6 Dense & 0.5940 (+0.0303) & 0.7523 (+0.0003) & 0.9634 (+0.0214) \\
250M 4-of-6 MoE & 0.5977 (+0.0089) & 0.8011 (+0.0342) & 0.9634 (+0.0141) \\
250M 5-of-6 Dense & 0.5786 (+0.1465) & 0.7763 (+0.0167) & 0.9593 (+0.0150) \\
250M 5-of-6 MoE & 0.6073 (+0.0124) & 0.8033 (+0.0356) & 0.9620 (+0.0148) \\
500M Symmetric Dense & 0.6079 (+0.0367) & 0.8033 (+0.0476) & 0.9645 (+0.0117) \\
500M Symmetric MoE & 0.6230 (+0.0215) & 0.7808 (+0.0225) & 0.9632 (+0.0072) \\
500M 4-of-6 Dense & 0.6141 (+0.0357) & 0.7988 (+0.0248) & -- \\
500M 4-of-6 MoE & 0.6233 (+0.0099) & 0.7800 (+0.0131) & 0.9604 (+0.0157) \\
500M 5-of-6 Dense & 0.6224 (+0.0646) & 0.7965 (+0.0231) & 0.9638 (+0.0240) \\
500M 5-of-6 MoE & 0.6196 (+0.0086) & 0.7890 (+0.0225) & -- \\
1B Symmetric Dense & -- & 0.7980 (+0.0504) & 0.9613 (+0.0156) \\
1B Symmetric MoE & -- & -- & 0.9641 (+0.0097) \\
1B 4-of-6 Dense$\dagger$ & 0.5133 (+0.0505) & 0.7620 (+0.0341) & 0.9663 (+0.0272) \\
1B 4-of-6 MoE & 0.6141 (+0.0229) & 0.7943 (+0.0444) & 0.9634 (+0.0057) \\
1B 5-of-6 Dense$\dagger$ & -- & -- & 0.9648 (+0.0204) \\
1B 5-of-6 MoE & -- & 0.8026 (+0.0244) & -- \\
\bottomrule
\end{tabular}

%% file: generated/baseline_esm2.tex
\begin{tabular}{@{}llrrrrrr@{}}
\toprule
Task & Metric & 8M & 35M & 150M & 650M & 3B & 15B \\
\midrule
Antibiotic resistance & Acc. & 0.9551 & 0.9619 & 0.9683 & 0.9785 & 0.9807 & 0.9774 \\
Cloning & AUROC & 0.8171 & 0.8290 & 0.8290 & 0.8302 & 0.8321 & 0.8430 \\
Enzyme activity & Pearson $r$ & 0.6696 & 0.6772 & 0.6877 & 0.7036 & 0.6942 & 0.7039 \\
GB1 fitness & Spearman $\rho$ & 0.8381 & 0.8164 & 0.8393 & 0.8464 & 0.8565 & 0.8663 \\
Fluorescence & Spearman $\rho$ & 0.5375 & 0.5548 & 0.5518 & 0.5716 & 0.5723 & 0.6317 \\
Fold & Acc. & 0.5671 & 0.6548 & 0.6912 & 0.7322 & 0.7663 & 0.7667 \\
Localization & Acc. & 0.6959 & 0.7387 & 0.7726 & 0.7897 & 0.7968 & 0.8055 \\
Material production & AUROC & 0.8546 & 0.8610 & 0.8648 & 0.8652 & 0.8658 & 0.8728 \\
Metal-ion binding & Acc. & 0.7398 & 0.7598 & 0.7644 & 0.7760 & 0.7931 & 0.7851 \\
Optimal pH & Spearman $\rho$ & 0.5197 & 0.4981 & 0.5236 & 0.5533 & 0.5759 & 0.5850 \\
Optimal temperature & Pearson $r$ & 0.6681 & 0.6837 & 0.7309 & 0.7666 & 0.7814 & 0.7973 \\
Peptide-HLA & AUROC & 0.9346 & 0.9376 & 0.9493 & 0.9549 & 0.9549 & 0.9567 \\
Solubility & Acc. & 0.7047 & 0.7164 & 0.7318 & 0.7377 & 0.7439 & 0.7618 \\
SSP-Q3 & Acc. & 0.7621 & 0.8026 & 0.8360 & 0.8585 & 0.8622 & 0.8626 \\
SSP-Q8 & Acc. & 0.6210 & 0.6640 & 0.7094 & 0.7419 & 0.7479 & 0.7470 \\
Stability & Spearman $\rho$ & 0.7416 & 0.7752 & 0.7701 & 0.7209 & 0.7525 & 0.7544 \\
TCR-pMHC & AUROC & 0.9479 & 0.9487 & 0.9461 & 0.9498 & 0.9550 & 0.9541 \\
Thermostability & MCC & 0.8119 & 0.8268 & 0.8689 & 0.9012 & 0.9204 & 0.9281 \\
Golden-PPI & AUROC & -- & -- & -- & -- & 0.5893 & 0.5869 \\
Human-PPI & Acc. & -- & -- & -- & -- & 0.9044 & 0.8892 \\
Yeast-PPI & Acc. & -- & -- & -- & 0.6532 & -- & 0.5636 \\
\bottomrule
\end{tabular}

%% file: generated/baseline_other.tex
\begin{tabular}{@{}llrrrr@{}}
\toprule
Task & Metric & 1B sym MoE & ProstT5 & ESMC-6B & ESM3-1B \\
\midrule
Antibiotic resistance & Acc. & 0.9606 & 0.9785 & 0.9717 & 0.9553 \\
Cloning & AUROC & 0.8511 & 0.8273 & 0.8396 & 0.8613 \\
Enzyme activity & Pearson $r$ & 0.6862 & 0.6838 & 0.7331 & 0.7097 \\
GB1 fitness & Spearman $\rho$ & 0.8272 & 0.9041 & 0.8575 & 0.8423 \\
Fluorescence & Spearman $\rho$ & 0.6123 & 0.6042 & 0.5807 & 0.5963 \\
Fold & Acc. & 0.5964 & 0.7691 & 0.5918 & 0.6933 \\
Localization & Acc. & 0.7525 & 0.7478 & 0.8119 & 0.7226 \\
Material production & AUROC & 0.8755 & 0.8671 & 0.8775 & 0.8828 \\
Metal-ion binding & Acc. & 0.7650 & 0.7940 & 0.7468 & 0.7701 \\
Optimal pH & Spearman $\rho$ & 0.5366 & 0.5211 & 0.5577 & 0.5400 \\
Optimal temperature & Pearson $r$ & 0.7046 & 0.6222 & 0.7910 & 0.7187 \\
Peptide-HLA & AUROC & 0.9561 & 0.9587 & 0.9312 & 0.9550 \\
Solubility & Acc. & 0.7708 & 0.7423 & 0.7723 & 0.7773 \\
SSP-Q3 & Acc. & -- & 0.8762 & 0.8923 & 0.9000 \\
SSP-Q8 & Acc. & -- & 0.7742 & 0.8032 & 0.8241 \\
Stability & Spearman $\rho$ & 0.7484 & 0.7734 & 0.7971 & 0.8363 \\
TCR-pMHC & AUROC & 0.9538 & 0.9545 & 0.9471 & 0.9493 \\
Thermostability & MCC & 0.8778 & 0.8455 & 0.9480 & 0.8899 \\
Golden-PPI & AUROC & 0.6862 & 0.5266 & 0.7041 & 0.6901 \\
Human-PPI & Acc. & 0.8651 & 0.5772 & 0.9084 & 0.8534 \\
Yeast-PPI & Acc. & 0.5845 & 0.6601 & 0.5654 & 0.6188 \\
\bottomrule
\end{tabular}

%% file: generated/baseline_lora.tex
\begin{tabular}{@{}llrr@{}}
\toprule
Task & Metric & ESMC-6B & ESM3-1B \\
\midrule
Metal-ion binding & Accuracy & 0.8026 & 0.8191 \\
Solubility & Accuracy & 0.8194 & 0.8028 \\
Material production & AUROC & 0.8886 & 0.8892 \\
Cloning & AUROC & 0.8711 & 0.8691 \\
Thermostability & MCC & 0.9616 & 0.9087 \\
Peptide-HLA & AUROC & 0.9405 & 0.9479 \\
TCR-pMHC & AUROC & 0.9395 & 0.9361 \\
Golden-PPI & PR-AUC & 0.7020 & 0.6952 \\
Human-PPI & Accuracy & 0.8861 & 0.8523 \\
Yeast-PPI & Accuracy & 0.5609 & 0.6447 \\
Fold & Multiclass acc. & 0.7260 & 0.7876 \\
Antibiotic resistance & Multiclass acc. & 0.9777 & 0.9747 \\
Localization & Multiclass acc. & 0.8344 & 0.7486 \\
Enzyme catalytic activity & Pearson $r$ & 0.7396 & 0.7406 \\
Stability & Spearman $\rho$ & 0.8342 & 0.8431 \\
GB1 fitness & Spearman $\rho$ & 0.9389 & 0.9468 \\
Fluorescence & Spearman $\rho$ & 0.6749 & 0.6772 \\
Optimal pH & Spearman $\rho$ & 0.6141 & 0.6043 \\
Optimal temperature & Pearson $r$ & 0.8069 & 0.7638 \\
SSP-Q3 & Residue acc. & 0.9065 & 0.9026 \\
SSP-Q8 & Residue acc. & 0.8333 & 0.8291 \\
Contact prediction & Top-$L/5$ acc. & 0.9458 & 0.9183 \\
\bottomrule
\end{tabular}

%% file: generated/routing_per_task.tex
\begin{tabular}{@{}llrrrr@{}}
\toprule
Task & Metric & Pairs & Mean change & $d_z$ & Mean JS \\
\midrule
Enzyme activity & Pearson $r$ & 14 & +0.0000 & +0.003 & 0.0214 \\
GB1 fitness & Spearman $\rho$ & 14 & -0.0387 & -1.137 & 0.0368 \\
Stability & Spearman $\rho$ & 14 & -0.0093 & -0.375 & 0.0310 \\
Material production & AUROC & 14 & +0.0012 & +0.368 & 0.0212 \\
Solubility & Acc. & 14 & +0.0083 & +1.161 & 0.0228 \\
Cloning & AUROC & 14 & +0.0020 & +0.341 & 0.0210 \\
Metal-ion binding & Acc. & 14 & +0.0021 & +0.121 & 0.0218 \\
Fold & Acc. & 14 & +0.0110 & +0.111 & 0.0242 \\
Fluorescence & Spearman $\rho$ & 14 & -0.0275 & -1.176 & 0.0377 \\
Optimal pH & Spearman $\rho$ & 14 & +0.0085 & +0.344 & 0.0206 \\
Optimal temperature & Pearson $r$ & 14 & +0.0161 & +0.762 & 0.0207 \\
Thermostability & MCC & 14 & +0.0047 & +0.437 & 0.0215 \\
Antibiotic resistance & Acc. & 14 & +0.0101 & +0.343 & 0.0196 \\
Localization & Acc. & 14 & +0.0033 & +0.218 & 0.0224 \\
\bottomrule
\end{tabular}

%% file: generated/routing_sensitivity.tex
\begin{tabular}{@{}lrrr@{}}
\toprule
Metric / budget handling & Pearson $r$ & Spearman $\rho$ & Profile mean $r$ \\
\midrule
Alternative metrics, full grid (14 tasks) & -0.897 & -0.675 & -0.722 \\
Primary metrics, full grid (14 tasks) & -0.898 & -0.666 & -0.723 \\
Primary metrics, matched budgets (14 tasks) & -0.878 & -0.626 & -0.705 \\
\addlinespace
Primary metrics, leave-3-out (11 tasks) & -0.015 & -0.227 & -- \\
Layer-averaged JS, 7 sym.\ ckpts (14 tasks) & -0.744 & -0.596 & -- \\
Layer-averaged JS, 7 sym.\ ckpts, leave-3-out (11) & -0.159 & -0.191 & -- \\
\bottomrule
\end{tabular}